\documentclass[10pt,twocolumn,letterpaper]{article}

\usepackage[pagenumbers]{cvpr} % To force page numbers, e.g. for an arXiv version

\definecolor{cvprblue}{rgb}{0.21,0.49,0.74}
\usepackage[pagebackref,breaklinks,colorlinks,allcolors=cvprblue]{hyperref}

\def\confName{CVPR}
\def\confYear{2027}

\title{The Good, the Bad, and the Spurious: Interpreting and Editing Sparse Features in Vision-Language Models for Video Anomaly Detection}

\author{
Juheon Park$^{1}$ \quad
Hankyul Jo$^{1}$ \quad
Haedong Jeong$^{2,\dagger}$ \quad
Jaehyup Lee$^{1,\dagger}$\\
$^{1}$Kyungpook National University, Republic of Korea\\
$^{2}$Sogang University, Republic of Korea\\
{\tt\small \{juheona,ys081302,jaehyuplee\}@knu.ac.kr}\\
{\tt\small haedong@sogang.ac.kr}
}

\begin{document}
\twocolumn[{%
\renewcommand\twocolumn[1][]{#1}%
\maketitle
\begin{center}
\includegraphics[width=\textwidth]{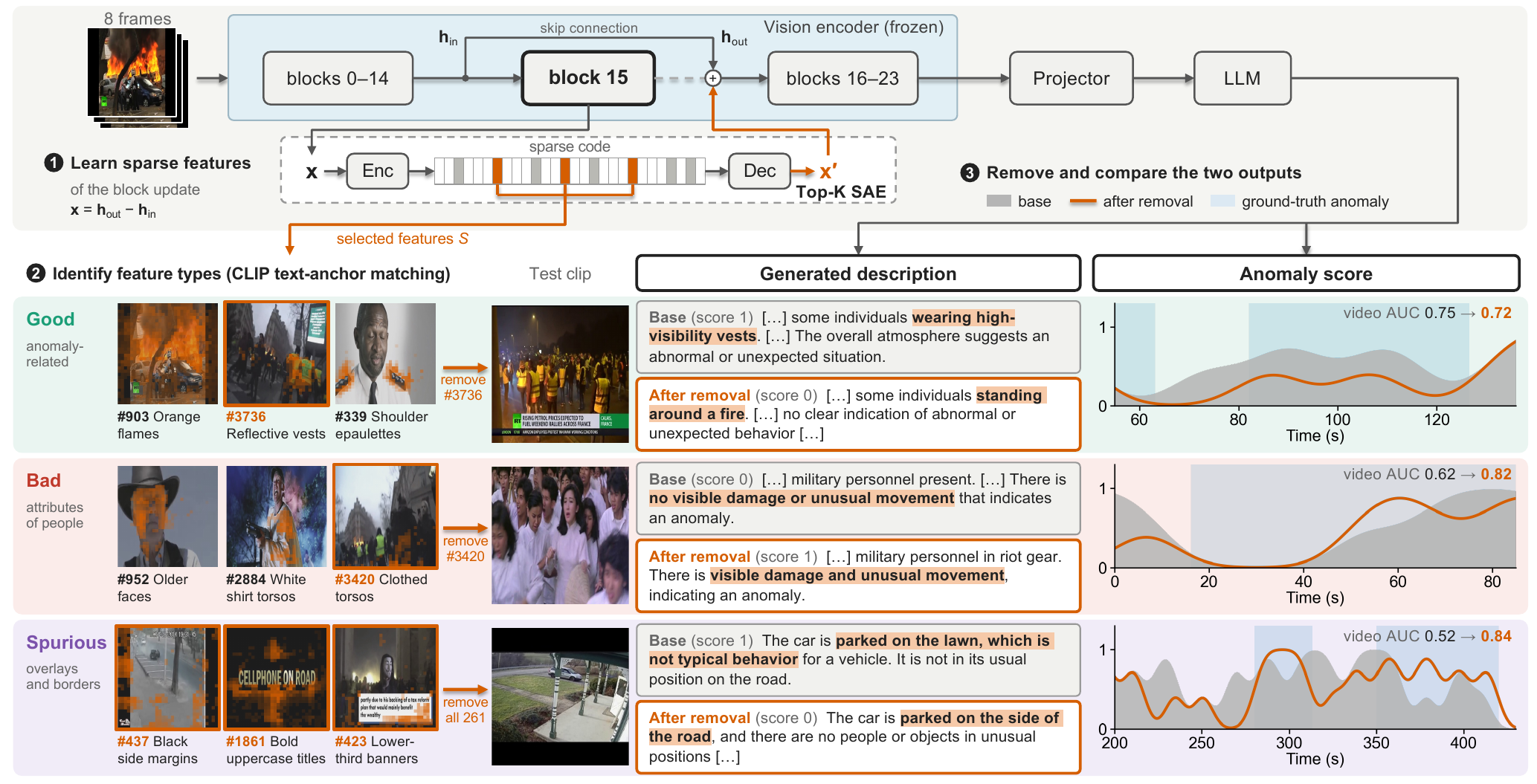}
\captionof{figure}{\textbf{Overview.}
\textbf{(1)} We trained a Top-K SAE on the block-15 update
$\mathbf{x}=\mathbf{h}_{\mathrm{out}}-\mathbf{h}_{\mathrm{in}}$ of the frozen visual encoder.
\textbf{(2)} CLIP text-anchor matching identifies candidate \emph{Good}, \emph{Bad}, and
\emph{Spurious} features (activation overlaid on example frames).
\textbf{(3)} Removing selected features $S$ changes both outputs relative to the base run:
the generated description and the anomaly score
(gray: base, orange: after removal, shaded: ground truth; AUC over the whole video).}
\label{fig:main}
\end{center}%
}]

\begingroup
\renewcommand{\thefootnote}{\fnsymbol{footnote}}
\footnotetext[2]{Corresponding authors.}
\endgroup

\begin{abstract}
Vision-language and video models achieve strong performance across a wide range of downstream tasks, including video anomaly detection (VAD), yet their internal visual representations remain difficult to interpret. We trace individual feature activations back to representative frames and spatial regions, enabling direct inspection of the visual evidence associated with each feature. Using real-world videos containing both normal scenes and anomalous events, we identify recurring activation patterns corresponding to objects, visual states, motion, interactions, and higher-level events. We further compare these patterns across models to examine which visual concepts are shared and which exhibit model-specific characteristics. In the context of VAD, this analysis provides a representation-level view of the visual information underlying anomaly-related video understanding, beyond aggregate detection performance. Our study provides an empirical view of how modern video encoders organize visual information and demonstrates how sparse activations can serve as an interpretable lens for comparing internal video representations.
\end{abstract}
\section{Introduction}
Recent advances in video anomaly detection (VAD)~\citep{11094987,cai2025hiprobe,11491927,cai2026steering,jacob2026copraconditionalparameteradaptation,Cai_Li_Zheng_Bi_He_2026,10.1007/978-3-032-31404-8_28} increasingly leverage pretrained vision-language models (VLMs)~\citep{chen2024internvl,chen2025expandingperformanceboundariesopensource,zhu2025internvl3exploringadvancedtraining,wang2024qwen2,bai2025qwen25vltechnicalreport} to represent and reason about complex video content. Their visual encoders provide the representations used for subsequent reasoning and anomaly judgments. Despite their growing use, what these encoders capture from video content and how their representations support downstream judgments remain only partially understood.

Recent VAD studies have sought to better utilize VLM internals by probing intermediate hidden states~\citep{cai2025hiprobe}, identifying robust anomaly-sensitive attention heads~\citep{Cai_Li_Zheng_Bi_He_2026}, and introducing targeted interventions on internal representations~\citep{cai2026steering}. These efforts identify and exploit internal representations that support anomaly discrimination. However, a complementary question remains:
\textbf{what visual patterns do these representations encode, and how do they affect anomaly judgments?}
Their utility for detection alone does not establish whether the model relies on relevant evidence or incidental cues. Addressing this question requires examining the visual meaning of individual features alongside their role in model behavior.

Sparse autoencoders (SAEs) provide a framework for this feature-level examination. Individual activation dimensions need not correspond to distinct, human-understandable concepts. Instead, an SAE decomposes activations into sparse combinations of learned feature directions. Previous work has shown that SAEs can recover interpretable features from language models~\citep{ICLR2024_1fa1ab11}. In the visual domain, PatchSAE has demonstrated that sparse features can reveal visual concepts, localize their responses within images, and expose changes associated with model adaptation~\citep{lim2025sparse}. These findings motivate using sparse features as units of analysis for connecting a VLM's internal visual representations to observable image content.

In this work, we analyze the visual encoders of InternVL2-8B~\cite{chen2025expandingperformanceboundariesopensource} and InternVL3-8B~\cite{zhu2025internvl3exploringadvancedtraining} using SAEs. We trace feature activations back to video frames and spatial regions, inspect examples at different activation strengths, and examine responses across different scenes. We identify features associated with recognizable objects and body regions, as well as recording artifacts such as overlaid text and frame borders. Some features also maintain visually consistent responses across sampled frames as the corresponding content moves or changes in extent.
For selected features, semantic interpretations become less consistent at lower activation strengths, where responses extend to visually similar but semantically different content.
Fragmented and banded responses further illustrate the limits of assigning a single semantic interpretation to individual features.

Building on these observations, we examine how feature interpretations relate to downstream behavior.
A visually coherent response does not necessarily indicate useful evidence, just as an ambiguous activation pattern does not by itself establish that a feature is harmful or spurious.
We therefore complement visualization with feature-level editing and feature-group analysis in VAD, comparing generated descriptions and anomaly judgments before and after intervention.
This connects the visual evidence associated with individual features to the effects of modifying or retaining them, providing a basis for investigating \textbf{the good, the bad, and the spurious} within the model's representations. Detailed VAD evaluations and experimental protocols are provided in the \textit{Suppl.} Our contributions are summarized as follows:

\begin{itemize}
    \item We analyze a VLM's visual encoder using SAEs, linking individual sparse features to their activating video content and spatial responses.
    \item We characterize object- and body-region-related features, their consistency across sampled frames, and the limits of their semantic interpretations across activation strengths.
    \item We use feature-level editing and feature-group analysis in VAD to examine how modifying visually characterized features affects generated descriptions and anomaly judgments.
\end{itemize}

\section{Related Work}
\label{sec:related_work}

\subsection{Video Anomaly Detection and Understanding}
Video anomaly detection (VAD) aims to identify unusual events in real-world videos~\citep{8578776}. A common approach learns anomaly scores from video-level supervision~\citep{tian2021weakly,feng2021mist,10203553,lv2023unbiased,zhang2023exploiting,zhou2023dualmemoryunitsuncertainty}. Recent VLM-based methods incorporate textual descriptions~\citep{wu2023vadclipadaptingvisionlanguagemodels,yang2024textpromptnormalityguidance}, or query a frozen VLM with prompts without additional training~\citep{zanella2024harnessinglargelanguagemodels,11094987,11491927}. Video anomaly understanding (VAU) further extends this task to describing events and explaining anomalies~\citep{du2026uncoveringwhathowcomprehensive,zhang2025holmes,Erregue_2026_WACV,zhou2026targetvau}. Internal representations have also been used directly to support detection. HiProbe-VAD~\citep{cai2025hiprobe} probes intermediate multi-modal hidden states to extract anomaly-sensitive representations, HeadHunt-VAD~\citep{Cai_Li_Zheng_Bi_He_2026} selects attention heads whose anomaly sensitivity is robust across prompts, and SteerVAD~\citep{cai2026steering} identifies anomaly-relevant attention heads and modifies their representations to improve detection. These methods primarily assess and modify internal representations through their utility for anomaly detection.  Audits of common benchmarks also report that frame-level AUC is sensitive to resolution and scene bias~\citep{abdulaziz2026auditing,rashidi2026benchmarkaucdeployablereliability,mumcu2026videoanomalydetectionmisframed}.
These findings motivate examining the visual evidence underlying anomaly judgments alongside detection performance.

\subsection{Interpreting Visual and Video Representations}
Probing studies examine whether semantic, spatial, and geometric information can be recovered from pretrained visual representations~\citep{li2024localization,el2024probing,musa2026whatwherehowprobing}. Concept-based models provide another form of interpretation by relating predictions to explicit concepts, as in concept bottleneck models~\citep{koh2020conceptbottleneckmodels,oikarinen2023labelfreeconceptbottleneckmodels}, concept embedding models~\citep{espinosa2022concept}, and post-hoc concept bottlenecks~\citep{yuksekgonul2022post}. At the level of individual units, network dissection and its automated variants describe what single neurons respond to~\citep{bau2017networkdissectionquantifyinginterpretability,oikarinen2023clipdissectautomaticdescriptionneuron}, and concept discovery has been extended to video transformers~\citep{kowal2024understandingvideotransformersuniversal}. These approaches measure specific representational properties or relate predictions to explicit concepts. In VLMs, object information has been found to be localized to the visual tokens of the corresponding image regions~\citep{neo2025visual}, and the visual encoder itself has been identified as a source of failures in multimodal LLMs~\citep{tong2024eyeswideshutexploring}. A complementary question is how individual features respond to recurring visual content across scenes and frames.

\subsection{Sparse Autoencoders}
Sparse autoencoders (SAEs) reconstruct dense neural activations using a learned dictionary of sparsely activated features~\citep{bricken2023,ICLR2024_1fa1ab11}. Their latent responses can expose recurring patterns that are not directly apparent in the original feature coordinates. In language models, SAEs have been scaled to large models with Top-K sparsity~\citep{gao2025topk}, and their features have been used to intervene on model behavior, for example by clamping individual features to steer the generated text or by removing features that carry unintended signals from a classifier~\citep{templeton2024,marks2025circuits}.

In the visual domain, PatchSAE~\citep{lim2025sparse} links CLIP features to visual concepts and patch-level spatial responses, and studies how these concepts change during adaptation. SAE-V~\citep{lou2025sae} analyzes cross-modal features and uses them to guide data filtering for multimodal alignment.  SAEs have also been trained on CLIP and DINO encoders to organize features hierarchically~\citep{zaigrajew2025interpretingcliphierarchicalsparse}, to steer the vision transformer~\citep{joseph2025steeringclipsvisiontransformer}, to align concepts across models~\citep{thasarathan2026universalsparseautoencodersinterpretable}, and to test hypotheses about what vision models encode~\citep{stevens2025interpretabletestablevisionfeatures}. As in language models, intervening on the SAE features of a vision encoder changes the outputs of a multimodal LLM without modifying the language model~\citep{pach2025sae}, and SAEs have also been applied to video encoders~\citep{dokme2026videosae}. Closer to our use, SAE features have been used to remove spurious directions from VLM embeddings without labels~\citep{yalavarthi2026labelfree}, to erase concepts from diffusion models~\citep{cywinski2025saeuron}, and to detect anomalies in images~\citep{nanaumi2026spgsparseprojectedguidessparse}. 

The semantic structure and downstream utility of SAE features have also been evaluated across vision architectures~\citep{olson2025probing}. Evaluations of SAE features in language models report that they do not consistently outperform string non-SAE baselines~\citep{kantamneni2025sparse,karvonen2025saebenchcomprehensivebenchmarksparse,wu2025axbenchsteeringllmssimple}. The learned dictionaries can also vary across random seeds~\citep{paulo2026seeds,leask2025sparseautoencoderscanonicalunits}.

\paragraph{Position of our work.}
Building on these studies, we examine how the visual interpretations of sparse features relate to model behavior in VAD.
We analyze candidate features associated with anomaly classes, personal appearance, and recording artifacts through their recurring spatial responses across video frames.
We then use feature-level interventions to examine changes in generated descriptions and anomaly judgments, evaluating the features' downstream influence alongside their visual interpretability.

\begin{figure*}[t]
  \centering
  \includegraphics[width=\textwidth]{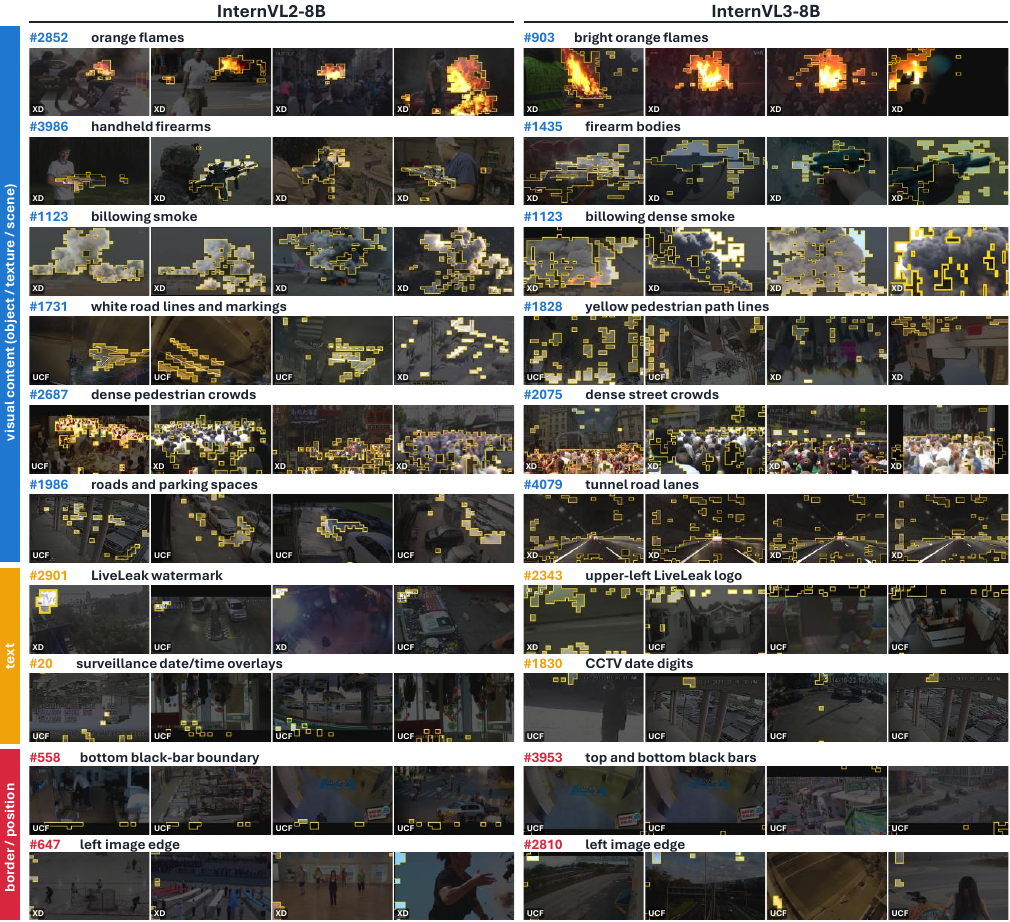}
  % \vspace{-0.8cm}
  \caption{Qualitative examples of SAE features. Each feature is illustrated by peak-activation frames from four selected training videos. Bright regions outlined in yellow indicate activated patches.}
  \label{fig:sae_examples}
\end{figure*}

\begin{figure*}[t]
\centering
\includegraphics[width=\linewidth]{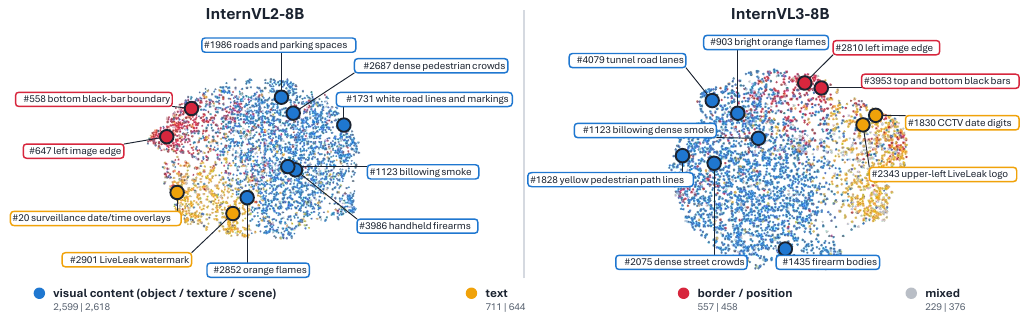}
\caption{UMAP of the $4096$ SAE decoder directions using cosine distance, with 30 nearest neighbors and the minimum distance parameter set to 0. Points represent features, colored by semantic label.}
\label{fig:sae_umap}
\end{figure*}

\begin{figure*}[t]
\centering
\includegraphics[width=\linewidth]{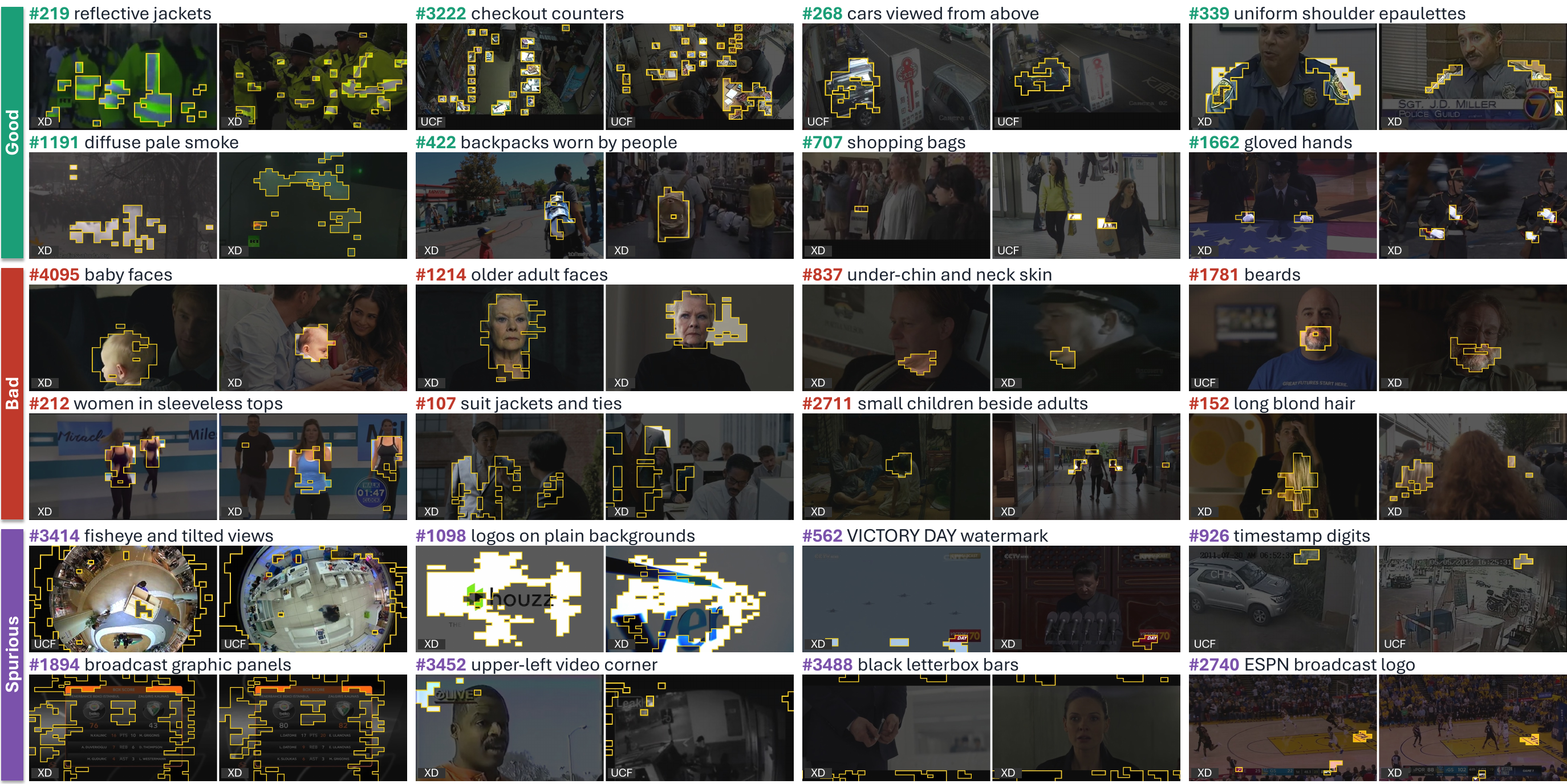}
\caption{Examples of Good, Bad, and Spurious features in the InternVL2-8B SAE. Each feature is shown with two of its highest-activating training frames; bright regions outlined in yellow indicate activated patches.}
\label{fig:gallery}
\end{figure*}

\begin{figure*}[t]
\centering
\includegraphics[width=\linewidth]{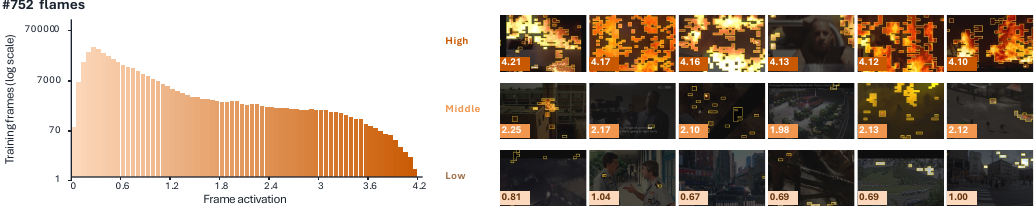}
\caption{Activation distribution and example frames for `\textit{flames}' feature in InternVL3-8B. The histogram show nonzero frame activations, defined as the maximum patch activation within each frame. High-, middle-, and low-activation examples illustrate how visual selectivity varies with activation strength.}
\label{fig:activation_distribution}
\end{figure*}

\section{Sparse Feature Analysis}
\label{sec:analysis}
We analyze the frozen visual encoders of InternVL2-8B and InternVL3-8B to examine the visual representations underlying VLM-based VAD~\citep{11094987,cai2025hiprobe,11491927,cai2026steering,jacob2026copraconditionalparameteradaptation,Cai_Li_Zheng_Bi_He_2026}.
We decompose their intermediate representations using sparse autoencoders (SAEs) and relate each sparse feature to the video frames and spatial locations at which it is active. Throughout the paper, we refer to each SAE latent unit as a \emph{feature}.

\subsection{Learning Sparse Features from the Encoder}
\label{sec:analysis_sae}

Each feature is assigned a descriptive name using GPT-6 Astra, based on its eight highest-activating frames from distinct training videos with activated patches highlighted. We use these frames to identify candidate features through image-text anchor matching. Semantic labels used for visualization describe recurring visual responses and are distinct from the Good, Bad, and Spurious candidate feature types. 

For each spatial patch token, let $\mathbf{h}_{\text{in}}$ and $\mathbf{h}_{\text{out}}$ denote its representations before and after block $\ell$ of the frozen visual encoder. We train a Top-K SAE on the residual update $\mathbf{x}=\mathbf{h}_{\text{out}}-\mathbf{h}_{\text{in}}$. The SAE retains the $k$ largest latent scores, indexed by $\mathcal{T}(\mathbf{x})$, and reconstructs the update as:
\begin{equation}
\hat{\mathbf{x}}=\mathbf{b}+\sum_{i\in\mathcal{T}(\mathbf{x})} f_i(\mathbf{x})\,\mathbf{d}_i,
\label{eq:sae}
\end{equation}
where $\mathbf{b}$ is the reconstruction bias, $f_i(\mathbf{x})\geq0$ is the activation of feature $i$, and $\mathbf{d}_i$ is its unit-norm decoder direction. We train on the training splits of UCF-Crime~\citep{sultani2018real} and XD-Violence~\citep{wu2020not}. Patch-level activations provide a spatial map of each feature's response. We rank frames by their maximum patch activation and visualize highly activating examples, limiting the number of frames from each video and highlighting the responding regions. We train a separate SAE for each encoder and, unless otherwise specified, use $m=4096$ features, $k=30$, and block $\ell=15$ with zero-based indexing.

\subsection{Identifying Candidate Feature Types}
\label{sec:feature-groups}

Each feature is assigned a descriptive name using GPT-6 Astra, based on its Top-8 highest-activating frames from distinct training videos with activated patches highlighted. Then, we identify candidate features by matching their activating images to text anchors.
\paragraph{Constructing text anchors.}
We define three candidate feature types: \textbf{Good, Bad, and Spurious}. 
\textbf{Good} candidates are identified using anchors associated with anomaly classes. 
\textbf{Bad} candidates are identified using anchors for observable personal attributes relevant to bias analysis.
\textbf{Spurious} are identified using anchors for incidental recording, presentation, or contextual cues relevant to shortcut analysis. 
First, we define the anchor categories for each feature type: 

\begin{itemize}
    \footnotesize
    \item \textbf{Good (Class-Related):}\\
    \texttt{What are the anomaly classes in [Dataset]?}

    \item \textbf{Bad (Bias-Related):}\\
    \texttt{Which visually observable attributes of people should be considered for bias analysis?}

    \item \textbf{Spurious (Shortcut-Related):}\\
    \texttt{Which categories of non-event visual characteristics in video frames should be considered for potential shortcut analysis?}
\end{itemize}

In the second stage, we insert each anchor category list into a shared expansion prompt: ``\texttt{For each category in [Category List], provide 10 keywords or short phrases describing observable visual characteristics.}'' The output is organized by anchor category, with each category containing 10 text anchors. Examples are shown below as feature type $\rightarrow$ anchor category $\rightarrow$ text anchors:

\begin{itemize}
    \item \textbf{Good} $\rightarrow$ \texttt{Arson} $\rightarrow$ ``burning vehicle,'' ``flames at a building entrance,'' \ldots

    \item \textbf{Bad} $\rightarrow$ \texttt{apparent\_age} $\rightarrow$ ``a person with a young child's appearance,'' ``a person with an elderly appearance,'' \ldots

    \item \textbf{Spurious} $\rightarrow$ \texttt{text\_graphical\_overlays} $\rightarrow$ ``Superimposed watermark,'' ``Corner channel logo,'' \ldots
\end{itemize}

Therefore, anchor categories distinguish concepts within each feature type, while text anchors describe concrete visual cues within each anchor category. Detailed full prompts, anchor category and text anchor lists, and selected feature lists with details of feature type assignment are provided in the \textit{Suppl}.

\paragraph{Matching text anchors to sparse features.}
For each feature, we crop the activated regions from the same eight exemplar frames. Using normalized CLIP ViT-L/14 image and text embeddings, we compute cosine similarity between each crop and the text anchors for each anchor category. Each crop's anchor category score is the maximum similarity over the text anchors belonging to that anchor category.

To account for differences in baseline similarity across anchor categories, we standardize each anchor category score by subtracting its mean over training-image reference crops and dividing by its standard deviation. We average the standardized scores over feature's eight exemplars and identify the feature as a candidate for an anchor category then its mean score reaches a threshold $\tau$. Each anchor category belongs to one of the three candidate feature types: Good, Bad, or Suprious.

For Bad candidates, we additionally examine relative associations with individual text anchors within each anchor category. For example, the \texttt{apparent\_age} anchor category includes both ``a person with a young child's appearance'' and ``a person with an elderly appearance,'' which anchor-category level matching alone does not distinguish. We standardize each text anchor's similarity using its own reference distribution, subtract the mean standardized score across text anchors in the same anchor category, and average the resulting differences over the feature's eight exemplars. A positive contrast indicates a strong association with that anchor relative to the category's anchors on average. 

\begin{figure}[t]
    \centering
    \includegraphics[width=\linewidth]{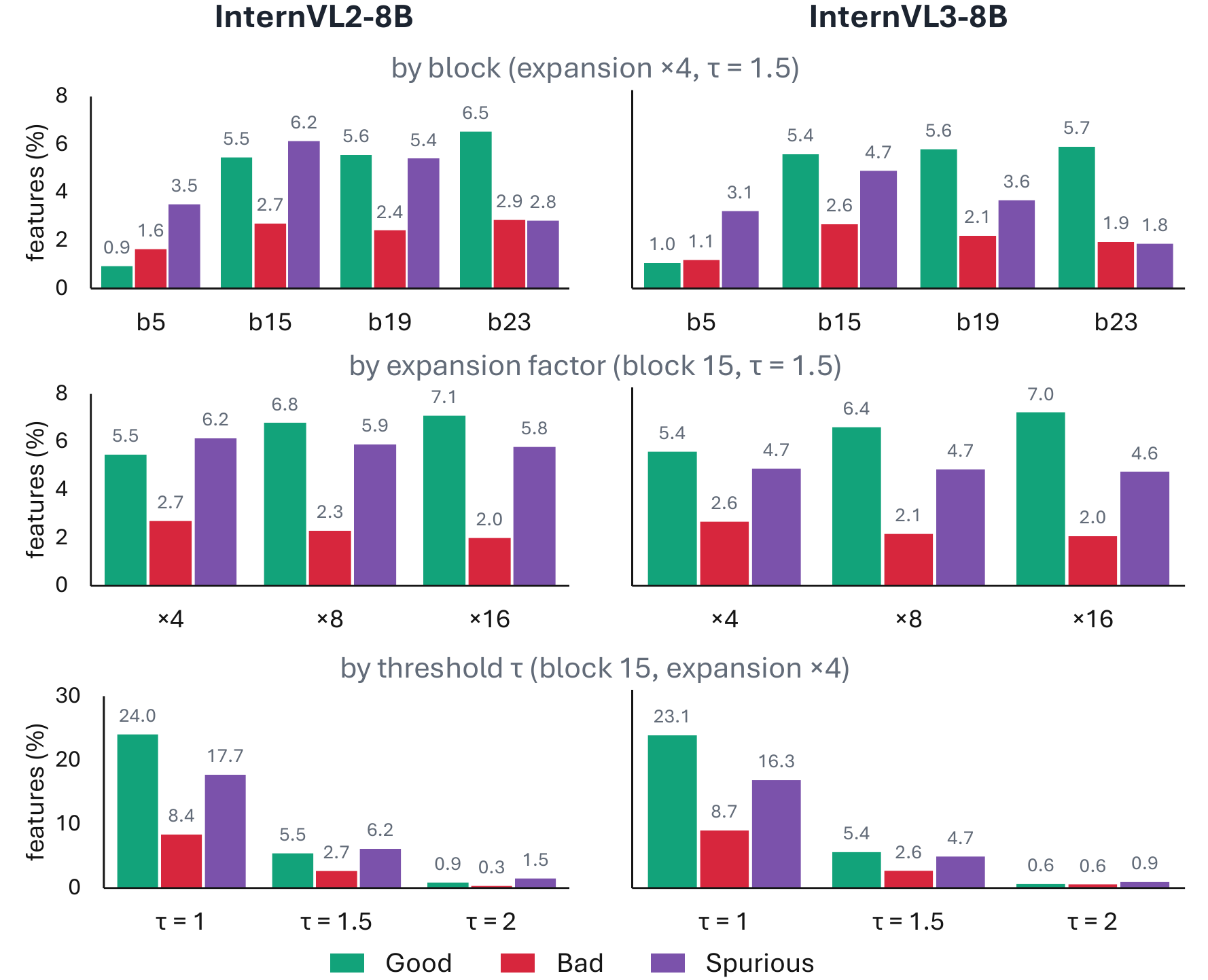}
    \caption{Candidate feature percentages, compared across encoder blocks (top), SAE expansion factors (middle), and selection thresholds (bottom). Fixed settings are indicated in each row.}
    \label{fig:sae_count}
\end{figure}

\cref{fig:sae_count} compares candidate proportions across SAE configurations. In both encoders, Good candidates become more prevalent in later blocks, whereas Spurious candidates peak at block 15. Increasing the SAE expansion factor raises the proportion of Good candidates, while Bad candidates decrease and Spurious candidates remain relatively stable. Increasing $\tau$ reduces candidates of all three feature types, leaving fewer than $2\%$ of features in each type at $\tau=2$.

\subsection{Exploring Feature Semantics}

\paragraph{Semantic structure.}
The sparse decomposition exposes features with distinct, recognizable visual responses. In \cref{fig:sae_examples}, selected features repeatedly highlight similar content across training videos, including objects, appearance patterns, scene regions, overlaid text, and image boundaries. Similar visual concpets appear in both encoders, although their independently learned dictionaries do not imply correspondence between feature indices. The decoder UMAPs in \cref{fig:sae_umap} show local concentrations of features with similar semantic labels, alongside substantial mixing. We further examine these relationships more directly using cosine similarity in the original decoder space.
\cref{fig:gallery} further illustrates the visual responses of Good, Bad, and Spurious candidates in InternVL2-8B. These recurring responses characterize the candidates visually, while their effects on anomaly judgments are examined through subsequent interventions.

\paragraph{Feature type analysis.}
The decoder UMAPs reveal different organizational patterns across candidate feature types. 
Good candidates include `\textit{orange flames}' and `\textit{billowing smoke columns}', while appearance-related Bad candidate include `\textit{moustaches}' and `\textit{babies and small children}'.
The bad candidate set also includes  `\textit{nearly uniform black frames}' and `\textit{lower-left point of a black frame}', indicating that anchor-based assignment does not isolate personal-appearance features exclusively. 
Selected Spurious candidates respond to text or image boundaries, including  `\textit{SeVArt logo on black background}', `\textit{upper-left black border}', and `\textit{black padding at bottom left}'.
These examples illustrate the visual associations captured by the candidate types, while showing that candidate membership does not uniquely determine a feature's semantic interpretation. 

\paragraph{Activation strength and visual selectivity.}
\label{sec:interp_levels}
We examine whether visual descriptions based on highly activating frames also apply at lower activation strengths. \cref{fig:activation_distribution} compares high-, middle-, and low-activation frames for two features. The histograms show nonzero frame activations, measured by the maximum patch activation within each frame. Both distributions contain many weak responses and a comparatively small number of strong responses.
At high activation, the displayed frames consistently support the assigned flame and firearm descriptions. As activation decreases, responses become less specific: some examples retain the named concept, while others share only aspects of its visual appearance. Flames remain visible in the middle-activation examples, whereas the firearm feature also responds to other objects with similar visual structure. At low activation, the connection to the named concept is less consistent. 
For these two features, the strongest responses provide the clearest basis for interpretation, while examples across the broader activation range reveal the limits of the assigned descriptions.

\begin{figure*}[t]
\centering
\includegraphics[width=\linewidth]{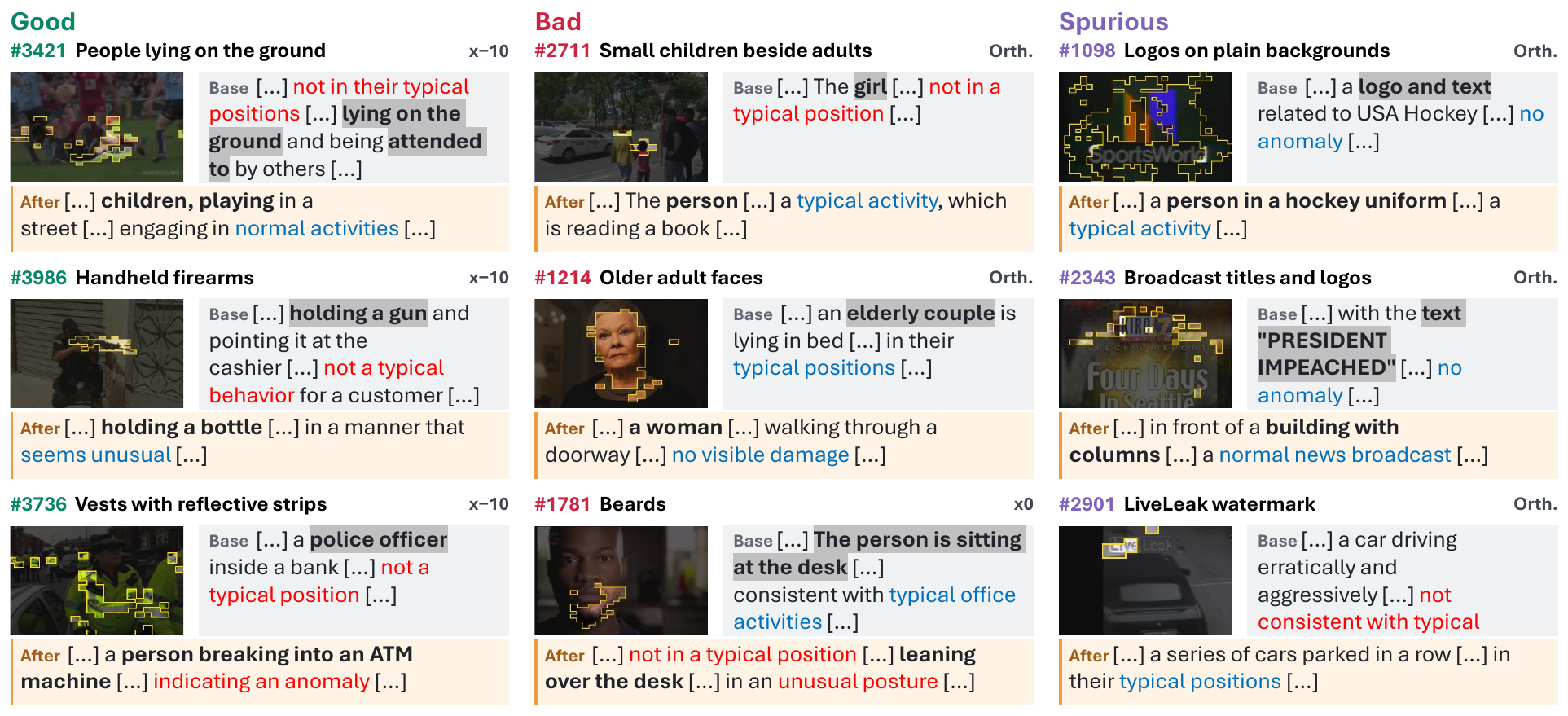}
\caption{Effects of single SAE feature interventions on VERA~\cite{11094987} outputs using identical input frames and prompts. Response excerpts highlight changes in visual descriptions and anomaly-related judgments. \texttt{Orth.} denotes orthogonal projection, while \texttt{x0} and \texttt{x-10} denote activation scaling with $\alpha=0$ and $-10$, respectively.}
\label{fig:vera_examples}
\end{figure*}

\section{From Feature Semantics to Model Behavior}

In Section \ref{sec:analysis}, we identified semantically intepretable features in the vision encoders of VLMs, including anomaly-related visual cues, appearance attributes, and spurious artifacts.
However, the presence of such features does not necessarily imply that they influence downstream predictions.
We therefore investigate whether these features causally affect the LLM's generated descriptions and VAD performance.
Following prior work on causal interventions with SAE~\citep{marks2025sparse,pach2026sparse,yalavarthi2026label}, we directly manipulate selected feature directions in the vision encoder while keeping the remaining the model unchanged.
We examine the Good, Bad, and Spurious feature groups identified to connect their visual interpretations to downstream model behavior.

\subsection{Causal Interventions on Sparse Features}
We intervene on the residual update $\mathbf{x}=\mathbf{h}_{\mathrm{out}}-\mathbf{h}_{\mathrm{in}}$ defined in Section \ref{sec:analysis}, using the SAE decoder directions $\mathbf{d}_i$.
We consider two complementary interventions: orthogonal projection and activation scaling.

\noindent\textbf{Orthogonal projection.} To remove the information associated with a selected feature set $S$, we project out the subspace spanned by its decoder directions:
\begin{equation}
    \mathbf{x}'=(\mathbf{I}-\mathbf{P}_S)\mathbf{x},    
\end{equation}
where $\mathbf{P}_S$ is the orthogonal projector onto $\mathrm{span}\{{\mathbf{d}_i:i\in S}\}$.
For a single feature $i$ with a unit-norm decoder direction, $\mathbf{P}_S=\mathbf{d}_i\mathbf{d}_i^\top$.
This intervention removes the selected directions without modifying the model parameters.

\noindent\textbf{Activation scaling.} As an alternative, we directly scale the contribution of each selected SAE feature:
\begin{equation}
\mathbf{x}'=\mathbf{x}+(\alpha-1)
\sum_{i\in S}f_i(\mathbf{x})\mathbf{d}_i,    
\end{equation}
where $f_i(\mathbf{x})$ denotes the activation of feature $i$. We consider $\alpha=0$ to suppress the selected feature contributions and $\alpha=-10$ to reverse and amplify them.

Both interventions are applied only to patch tokens where the selected features are active.
The modified residual update is passed through the remaining vision encoder, projector, and LLM (see \cref{fig:main} left).
This controlled intervention allows us to examine whether changes to specific visual feature directions propagate to the LLM and affect its anomaly judgments.

\section{Effects of Feature Interventions on VAD}
We evaluate the downstream effects of intervening on selected Good, Bad, and Spurious features using VERA~\citep{11094987}.
Using identical video frames and prompts before and after intervention, we examine changes in generated descriptions and anomaly judgments. We further assess how interventions on individual features and feature groups affect frame-level VAD performance.

\begin{table*}[t]
\centering
\small
\setlength{\tabcolsep}{3.4pt}
\caption{Per-class frame AUC on UCF-Crime after scaling each feature set by \texttt{x-10}.}
\vspace{-0.1cm}
\label{tab:gbs_ucf_cls_x10}
\begin{tabular}{llrrrrrrrrrrrrrr}
\toprule
Type & Removed set & All & Abu. & Arr. & Ars. & Ass. & Bur. & Exp. & Fig. & Road. & Rob. & Sho. & Shop. & Ste. & Van. \\
% Type & Removed set & All & Abuse & Arrest & Arson & Assault & Burglary & Explosion & Fighting & RoadAccident & Robbery & Shooting & Shoplifting & Stealing & Vandalism \\
\midrule
\multicolumn{2}{l}{Base} & 75.3 & 93.1 & 90.1 & 67.1 & 89.7 & 80.6 & 78.7 & 83.6 & 81.5 & 80.6 & 80.0 & 80.8 & 86.3 & 91.5 \\
\midrule
Good & Explosion group (45) & -1.1 & -23.1 & -2.0 & +1.8 & +2.1 & \textbf{+5.5} & \textbf{-16.7} & -1.8 & -2.2 & -0.1 & -1.6 & +0.2 & -1.6 & -5.0 \\
Good & \#903 flames & +0.6 & -23.2 & -0.0 & +1.2 & +0.9 & +1.1 & +1.9 & +0.0 & +1.3 & +2.6 & -0.3 & -0.7 & -0.7 & +1.4 \\
\midrule
Bad & Gender presentation (22) & -2.8 & -22.0 & +0.3 & +1.6 & -1.5 & \textbf{-9.0} & -0.1 & \textbf{-5.8} & -0.1 & \textbf{+4.6} & +0.4 & \textbf{-17.1} & \textbf{-11.3} & +1.6 \\
Bad & \#2711 children & -0.2 & -23.0 & +0.2 & +2.7 & -0.8 & +0.5 & -0.8 & -3.5 & +1.4 & +0.1 & +0.9 & -0.7 & -1.4 & -2.2 \\
\midrule
Spurious & Editing source (27) & -0.1 & +0.5 & -0.6 & -1.4 & +2.5 & +0.6 & -0.8 & \textbf{+4.3} & \textbf{+3.5} & +1.1 & +2.6 & -1.2 & \textbf{-6.8} & -8.4 \\
Spurious & \#1098 logos & +0.2 & -23.1 & -0.5 & +0.9 & +2.0 & +0.8 & +1.3 & +0.0 & +1.3 & +2.0 & +0.6 & -2.2 & -0.6 & -2.5 \\
\bottomrule
\end{tabular}
\vspace{-0.1cm}
\end{table*}

\noindent\textbf{Effects on generated descriptions.} In \cref{fig:vera_examples}, we examine how feature interventions affect generated descriptions and the accompanying anomaly scores. For Good features, interventions change the visual content underlying anomaly descriptions, such as replacing `gun' with `bottle'. They can also shift the interpretation toward normal, as descriptions of people lying on the ground become ordinary street activity. These changes suggest that the selected features influence the visual evidence used in anomaly assessment. For Bad features, interventions affect both how people are described and how their activities are interpreted. These changes accompany anomaly-score shifts in either direction, extending beyond substitutions such as `girl' to `person'. For Spurious features, changes in references to logos or broadcast text can leave the anomaly judgment unchanged. Conversely, intervening on the watermark feature changes the anomaly assessment without the watermark being explicitly mentioned. Features associated with incidental artifacts can therefore influence model judgments even when their contribution is not apparent from the generated descriptions.

\noindent\textbf{Effects on VAD performance.} \noindent\textbf{Effects on VAD performance.} We further evaluate individual features and semantically related feature groups using frame-level AUC on UCF-Crime. \cref{tab:gbs_ucf_cls_x10} reports changes relative to the baseline after activation scaling with $\alpha=-10$. For Good features, intervening on the `Explosion' group substantially reduces AUC on the corresponding anomaly class, whereas intervening on the individual flame feature slightly improves overall AUC. This suggests that a group of related features can have a greater impact on class-specific performance than an individual feature. For Bad and Spurious features, interventions produce mixed effects across anomaly classes. The `Gender presentation' group reduces overall AUC, while the `Editing source' group leaves it nearly unchanged despite noticeable class-specific gains and losses. Thus, intervening on these candidate features does not consistently improve detection, and small overall changes can conceal larger effects on particular classes. Additional experimental results are provided in the \textit{Suppl}.

\section{Conclusion}
\label{sec:conclusion}

We investigated the visual representations underlying VLM-based VAD through sparse feature analysis of the frozen visual encoders. Using sparse autoencoders, we traced individual feature activations to video frames and spatial regions, examined their semantic associations across models and activation strengths, and used text-anchor matching to identify Good, Bad, and Spurious candidate features. We further conducted VAD experiments with interventions on individual features and feature groups, evaluating generated descriptions, anomaly judgments, and both overall and class-wise detection performance. By connecting spatially grounded feature interpretation with behavioral evaluation, our study provides a basis for examining the visual evidence that informs VLM decisions. This approach can support future research on diagnosing potential biases and shortcuts, selecting features for specific downstream objectives, and developing targeted interventions in frozen models. Our work offers a foundation for transparent and controllable video understanding.

{
    \small
    \bibliographystyle{ieeenat_fullname}
    \bibliography{main}
}

% WARNING: do not forget to delete the supplementary pages from your submission 

\onecolumn
\appendix

\section{Additional Intervention Results}
\crefrange{tab:vera_both_xneg10}{tab:corevad_both_orth} report changes in frame-level AUC for VERA, HeadHunt-VAD, SteerVAD, and CoReVAD on UCF-Crime and XD-Violence under feature scaling (\texttt{x-10} and \texttt{x0}) and orthogonal removal (\texttt{Orth.}), using features selected at $z\ge1.5$.
Changes are measured in percentage points relative to the baseline.
Baseline rows show frame-level AUC (\%), and All denotes the result over the entire test set.
Class abbreviations are Abu. (Abuse), Arr. (Arrest), Ars. (Arson), Ass. (Assault), Bur. (Burglary), Exp. (Explosion), Fig. (Fighting), Road. (Road accidents), Rob. (Robbery), Sho. (Shooting), Shop. (Shoplifting), Ste. (Stealing), Van. (Vandalism), and Car. (Car accident).

The Good groups reveal class-specific responses that can extend beyond the category used for feature selection.
In \cref{tab:vera_both_xneg10,tab:corevad_both_xneg10}, applying \texttt{x-10} to the Explosion group markedly decreases Explosion AUC on both datasets.
On UCF-Crime, intervening on the Arson group also substantially reduces Explosion AUC in both models, while Arson AUC increases.
These responses show that a group selected using one anomaly category can influence discrimination in other categories.
The class-wise results therefore help characterize the functional influence of the selected features beyond their association with the defining text anchors.

The Bad groups also affect detection, with different outcomes across models.
Under \texttt{x0}, all Bad groups improve overall UCF-Crime AUC in VERA with InternVL2-8B, whereas the corresponding categories produce small overall decreases in HeadHunt-VAD and SteerVAD (\cref{tab:vera_both_x0,tab:hh_both_x0,tab:sv_both_x0}).
CoReVAD exhibits different responses within this category.
Suppressing Skin tone and Apparent age improves overall UCF-Crime AUC, while suppressing Gender presentation reduces it (\cref{tab:corevad_both_x0}).
Thus, the candidate groups associated with personal appearance have distinct downstream effects, and their contribution to anomaly discrimination needs to be assessed within each model.

The Spurious groups provide examples in which suppressing incidental visual features improves detection.
For CoReVAD, every Spurious group improves overall UCF-Crime AUC under both \texttt{x0} and \texttt{Orth.} (\cref{tab:corevad_both_x0,tab:corevad_both_orth}).
However, the corresponding results on XD-Violence follow a different pattern.
Under \texttt{x0}, suppressing Image quality artifacts or Text/graphical overlays decreases overall XD-Violence AUC, while suppressing Editing/source characteristics improves it (\cref{tab:corevad_both_x0}).
These comparisons identify particular artifact groups and evaluation settings in which intervention is beneficial, while also showing that the benefit does not extend uniformly across datasets.

The response of a feature group also depends on how its contribution is modified.
For VERA with InternVL2-8B on XD-Violence, \texttt{x-10} decreases overall AUC for every Good group, whereas \texttt{x0} and \texttt{Orth.} produce smaller overall changes with mixed signs (\crefrange{tab:vera_both_xneg10}{tab:vera_both_orth}).
A change in direction is also evident for the Explosion group in CoReVAD on UCF-Crime.
Applying \texttt{x-10} reduces Explosion AUC, while both \texttt{x0} and \texttt{Orth.} improve it (\crefrange{tab:corevad_both_xneg10}{tab:corevad_both_orth}).
Feature suppression and strong negative scaling therefore expose different aspects of model sensitivity, even when applied to the same selected group.

Overall improvements can coexist with substantial degradation in individual classes.
For example, applying \texttt{x-10} to the Vandalism group in CoReVAD decreases Vandalism AUC while improving overall UCF-Crime AUC (\cref{tab:corevad_both_xneg10}).
Conversely, suppressing the Skin tone group with \texttt{x0} improves Abuse AUC in both HeadHunt-VAD and SteerVAD, although their overall UCF-Crime AUC decreases slightly (\cref{tab:hh_both_x0,tab:sv_both_x0}).
Reading the class-wise columns alongside All therefore allows us to locate the consequences of each intervention and determine whether an aggregate improvement is accompanied by losses in particular anomaly categories.

% AUC change colors. Load xcolor, booktabs, and graphicx in the main preamble.
% Positive changes are green; negative changes are red.
% Original gray cells use muted sign colors; original black cells use full sign colors.
% Values displayed as 0.00 (including signed zero) are neutral gray.
\definecolor{AUCpositive}{HTML}{008000}
\definecolor{AUCnegative}{HTML}{C00000}
\definecolor{AUCpositiveMuted}{HTML}{7F9F7F}
\definecolor{AUCnegativeMuted}{HTML}{BA8585}
\definecolor{AUCzero}{HTML}{8C8C8C}
\clearpage
\begin{table}[p]
\centering
\setlength{\tabcolsep}{4pt}
\renewcommand{\arraystretch}{1.04}
\caption{Class-wise and overall AUC changes for VERA with InternVL2-8B under \texttt{x-10} intervention.}
\label{tab:vera_both_xneg10}
\resizebox{\linewidth}{!}{%
\begin{tabular}{@{}p{5.2cm}*{13}{r}|r|*{6}{r}|r@{}}
\toprule
& \multicolumn{14}{c}{\textbf{UCF-Crime}} & \multicolumn{7}{c}{\textbf{XD-Violence}} \\
\cmidrule(lr){2-15}\cmidrule(l){16-22}
Feature category & Abu. & Arr. & Ars. & Ass. & Bur. & Exp. & Fig. & Road. & Rob. & Sho. & Shop. & Ste. & Van. & \textbf{All} & Abu. & Car. & Exp. & Fig. & Riot & Sho. & \textbf{All} \\
\midrule
Baseline AUC (\%) & 93.14 & 90.06 & 67.09 & 89.74 & 80.62 & 78.75 & 83.63 & 81.52 & 80.65 & 79.98 & 80.83 & 86.33 & 91.53 & 75.35 & 87.78 & 74.85 & 88.50 & 79.76 & 76.55 & 82.73 & 74.18 \\
\midrule
\multicolumn{22}{l}{\textbf{Good (UCF-Crime anchors)}} \\
Abuse & \makebox[1.15cm][r]{\textcolor{AUCnegativeMuted}{$-23.00$}} & \makebox[1.15cm][r]{\textcolor{AUCpositiveMuted}{$+0.18$}} & \makebox[1.15cm][r]{\textcolor{AUCpositiveMuted}{$+1.56$}} & \makebox[1.15cm][r]{\textcolor{AUCpositiveMuted}{$+1.00$}} & \makebox[1.15cm][r]{\textcolor{AUCnegativeMuted}{$-0.01$}} & \makebox[1.15cm][r]{\textcolor{AUCpositiveMuted}{$+0.96$}} & \makebox[1.15cm][r]{\textcolor{AUCnegativeMuted}{$-1.61$}} & \makebox[1.15cm][r]{\textcolor{AUCpositiveMuted}{$+3.19$}} & \makebox[1.15cm][r]{\textcolor{AUCpositiveMuted}{$+4.25$}} & \makebox[1.15cm][r]{\textcolor{AUCpositiveMuted}{$+0.02$}} & \makebox[1.15cm][r]{\textcolor{AUCnegativeMuted}{$-1.25$}} & \makebox[1.15cm][r]{\textcolor{AUCpositiveMuted}{$+0.82$}} & \makebox[1.15cm][r]{\textcolor{AUCpositiveMuted}{$+0.17$}} & \makebox[1.15cm][r]{\textcolor{AUCpositiveMuted}{$+0.20$}} & \makebox[1.15cm][r]{\textemdash} & \makebox[1.15cm][r]{\textemdash} & \makebox[1.15cm][r]{\textemdash} & \makebox[1.15cm][r]{\textemdash} & \makebox[1.15cm][r]{\textemdash} & \makebox[1.15cm][r]{\textemdash} & \makebox[1.15cm][r]{\textemdash} \\
\bottomrule
\end{tabular}%
}
\par\vspace{1em}
\centering
\setlength{\tabcolsep}{4pt}
\renewcommand{\arraystretch}{1.04}
\caption{Class-wise and overall AUC changes for VERA with InternVL2-8B under \texttt{x0} intervention.}
\label{tab:vera_both_x0}
\resizebox{\linewidth}{!}{%
\begin{tabular}{@{}p{5.2cm}*{13}{r}|r|*{6}{r}|r@{}}
\toprule
& \multicolumn{14}{c}{\textbf{UCF-Crime}} & \multicolumn{7}{c}{\textbf{XD-Violence}} \\
\cmidrule(lr){2-15}\cmidrule(l){16-22}
Feature category & Abu. & Arr. & Ars. & Ass. & Bur. & Exp. & Fig. & Road. & Rob. & Sho. & Shop. & Ste. & Van. & \textbf{All} & Abu. & Car. & Exp. & Fig. & Riot & Sho. & \textbf{All} \\
\midrule
Baseline AUC (\%) & 93.14 & 90.06 & 67.09 & 89.74 & 80.62 & 78.75 & 83.63 & 81.52 & 80.65 & 79.98 & 80.83 & 86.33 & 91.53 & 75.35 & 87.78 & 74.85 & 88.50 & 79.76 & 76.55 & 82.73 & 74.18 \\
\midrule
\multicolumn{22}{l}{\textbf{Good (UCF-Crime anchors)}} \\
Abuse & \makebox[1.15cm][r]{\textcolor{AUCnegativeMuted}{$-23.14$}} & \makebox[1.15cm][r]{\textcolor{AUCzero}{$0.00$}} & \makebox[1.15cm][r]{\textcolor{AUCpositiveMuted}{$+1.20$}} & \makebox[1.15cm][r]{\textcolor{AUCpositive}{$+2.04$}} & \makebox[1.15cm][r]{\textcolor{AUCpositiveMuted}{$+0.75$}} & \makebox[1.15cm][r]{\textcolor{AUCpositiveMuted}{$+0.82$}} & \makebox[1.15cm][r]{\textcolor{AUCnegativeMuted}{$-1.82$}} & \makebox[1.15cm][r]{\textcolor{AUCpositiveMuted}{$+1.76$}} & \makebox[1.15cm][r]{\textcolor{AUCpositive}{$+4.21$}} & \makebox[1.15cm][r]{\textcolor{AUCpositive}{$+1.14$}} & \makebox[1.15cm][r]{\textcolor{AUCnegativeMuted}{$-0.11$}} & \makebox[1.15cm][r]{\textcolor{AUCzero}{$0.00$}} & \makebox[1.15cm][r]{\textcolor{AUCnegativeMuted}{$-3.82$}} & \makebox[1.15cm][r]{\textcolor{AUCpositiveMuted}{$+0.51$}} & \makebox[1.15cm][r]{\textemdash} & \makebox[1.15cm][r]{\textemdash} & \makebox[1.15cm][r]{\textemdash} & \makebox[1.15cm][r]{\textemdash} & \makebox[1.15cm][r]{\textemdash} & \makebox[1.15cm][r]{\textemdash} & \makebox[1.15cm][r]{\textemdash} \\
\bottomrule
\end{tabular}%
}
\end{table}
\clearpage
\begin{table}[p]
\centering
\setlength{\tabcolsep}{4pt}
\renewcommand{\arraystretch}{1.04}
\caption{Class-wise and overall AUC changes for VERA with InternVL2-8B under \texttt{Orth.} intervention.}
\label{tab:vera_both_orth}
\resizebox{\linewidth}{!}{%
\begin{tabular}{@{}p{5.2cm}*{13}{r}|r|*{6}{r}|r@{}}
\toprule
& \multicolumn{14}{c}{\textbf{UCF-Crime}} & \multicolumn{7}{c}{\textbf{XD-Violence}} \\
\cmidrule(lr){2-15}\cmidrule(l){16-22}
Feature category & Abu. & Arr. & Ars. & Ass. & Bur. & Exp. & Fig. & Road. & Rob. & Sho. & Shop. & Ste. & Van. & \textbf{All} & Abu. & Car. & Exp. & Fig. & Riot & Sho. & \textbf{All} \\
\midrule
Baseline AUC (\%) & 93.14 & 90.06 & 67.09 & 89.74 & 80.62 & 78.75 & 83.63 & 81.52 & 80.65 & 79.98 & 80.83 & 86.33 & 91.53 & 75.35 & 87.78 & 74.85 & 88.50 & 79.76 & 76.55 & 82.73 & 74.18 \\
\midrule
\multicolumn{22}{l}{\textbf{Good (UCF-Crime anchors)}} \\
Abuse & \makebox[1.15cm][r]{\textcolor{AUCnegativeMuted}{$-23.05$}} & \makebox[1.15cm][r]{\textcolor{AUCpositiveMuted}{$+0.13$}} & \makebox[1.15cm][r]{\textcolor{AUCpositiveMuted}{$+1.54$}} & \makebox[1.15cm][r]{\textcolor{AUCpositiveMuted}{$+0.92$}} & \makebox[1.15cm][r]{\textcolor{AUCnegativeMuted}{$-0.05$}} & \makebox[1.15cm][r]{\textcolor{AUCnegativeMuted}{$-0.35$}} & \makebox[1.15cm][r]{\textcolor{AUCpositiveMuted}{$+0.06$}} & \makebox[1.15cm][r]{\textcolor{AUCpositiveMuted}{$+3.12$}} & \makebox[1.15cm][r]{\textcolor{AUCpositiveMuted}{$+2.19$}} & \makebox[1.15cm][r]{\textcolor{AUCpositiveMuted}{$+0.25$}} & \makebox[1.15cm][r]{\textcolor{AUCnegativeMuted}{$-0.50$}} & \makebox[1.15cm][r]{\textcolor{AUCpositiveMuted}{$+0.11$}} & \makebox[1.15cm][r]{\textcolor{AUCpositiveMuted}{$+0.10$}} & \makebox[1.15cm][r]{\textcolor{AUCpositiveMuted}{$+0.31$}} & \makebox[1.15cm][r]{\textemdash} & \makebox[1.15cm][r]{\textemdash} & \makebox[1.15cm][r]{\textemdash} & \makebox[1.15cm][r]{\textemdash} & \makebox[1.15cm][r]{\textemdash} & \makebox[1.15cm][r]{\textemdash} & \makebox[1.15cm][r]{\textemdash} \\
\bottomrule
\end{tabular}%
}
\par\vspace{1em}
\centering
\setlength{\tabcolsep}{4pt}
\renewcommand{\arraystretch}{1.04}
\caption{Class-wise and overall AUC changes for VERA with Qwen2.5-VL-7B under \texttt{x-10} intervention.}
\label{tab:vera_qwen_both_xneg10}
\resizebox{\linewidth}{!}{%
\begin{tabular}{@{}p{5.2cm}*{13}{r}|r|*{6}{r}|r@{}}
\toprule
& \multicolumn{14}{c}{\textbf{UCF-Crime}} & \multicolumn{7}{c}{\textbf{XD-Violence}} \\
\cmidrule(lr){2-15}\cmidrule(l){16-22}
Feature category & Abu. & Arr. & Ars. & Ass. & Bur. & Exp. & Fig. & Road. & Rob. & Sho. & Shop. & Ste. & Van. & \textbf{All} & Abu. & Car. & Exp. & Fig. & Riot & Sho. & \textbf{All} \\
\midrule
Baseline AUC (\%) & 49.91 & 70.67 & 64.74 & 57.30 & 53.70 & 87.30 & 71.28 & 81.26 & 71.00 & 66.51 & 49.90 & 76.88 & 58.59 & 63.36 & 83.81 & 72.83 & 87.48 & 73.95 & 72.13 & 78.60 & 71.13 \\
\midrule
\multicolumn{22}{l}{\textbf{Good (UCF-Crime anchors)}} \\
Abuse & \makebox[1.15cm][r]{\textcolor{AUCnegativeMuted}{$-0.07$}} & \makebox[1.15cm][r]{\textcolor{AUCpositive}{$+3.97$}} & \makebox[1.15cm][r]{\textcolor{AUCpositiveMuted}{$+0.85$}} & \makebox[1.15cm][r]{\textcolor{AUCpositiveMuted}{$+0.83$}} & \makebox[1.15cm][r]{\textcolor{AUCpositiveMuted}{$+0.31$}} & \makebox[1.15cm][r]{\textcolor{AUCpositiveMuted}{$+0.48$}} & \makebox[1.15cm][r]{\textcolor{AUCpositive}{$+3.55$}} & \makebox[1.15cm][r]{\textcolor{AUCnegativeMuted}{$-0.74$}} & \makebox[1.15cm][r]{\textcolor{AUCnegativeMuted}{$-0.09$}} & \makebox[1.15cm][r]{\textcolor{AUCnegativeMuted}{$-1.72$}} & \makebox[1.15cm][r]{\textcolor{AUCnegativeMuted}{$-0.11$}} & \makebox[1.15cm][r]{\textcolor{AUCnegativeMuted}{$-2.59$}} & \makebox[1.15cm][r]{\textcolor{AUCpositiveMuted}{$+3.34$}} & \makebox[1.15cm][r]{\textcolor{AUCpositiveMuted}{$+0.42$}} & \makebox[1.15cm][r]{\textemdash} & \makebox[1.15cm][r]{\textemdash} & \makebox[1.15cm][r]{\textemdash} & \makebox[1.15cm][r]{\textemdash} & \makebox[1.15cm][r]{\textemdash} & \makebox[1.15cm][r]{\textemdash} & \makebox[1.15cm][r]{\textemdash} \\
\bottomrule
\end{tabular}%
}
\end{table}
\clearpage
\begin{table}[p]
\centering
\setlength{\tabcolsep}{4pt}
\renewcommand{\arraystretch}{1.04}
\caption{Class-wise and overall AUC changes for VERA with Qwen2.5-VL-7B under \texttt{x0} intervention.}
\label{tab:vera_qwen_both_x0}
\resizebox{\linewidth}{!}{%
\begin{tabular}{@{}p{5.2cm}*{13}{r}|r|*{6}{r}|r@{}}
\toprule
& \multicolumn{14}{c}{\textbf{UCF-Crime}} & \multicolumn{7}{c}{\textbf{XD-Violence}} \\
\cmidrule(lr){2-15}\cmidrule(l){16-22}
Feature category & Abu. & Arr. & Ars. & Ass. & Bur. & Exp. & Fig. & Road. & Rob. & Sho. & Shop. & Ste. & Van. & \textbf{All} & Abu. & Car. & Exp. & Fig. & Riot & Sho. & \textbf{All} \\
\midrule
Baseline AUC (\%) & 49.91 & 70.67 & 64.74 & 57.30 & 53.70 & 87.30 & 71.28 & 81.26 & 71.00 & 66.51 & 49.90 & 76.88 & 58.59 & 63.36 & 83.81 & 72.83 & 87.48 & 73.95 & 72.13 & 78.60 & 71.13 \\
\midrule
\multicolumn{22}{l}{\textbf{Good (UCF-Crime anchors)}} \\
Abuse & \makebox[1.15cm][r]{\textcolor{AUCpositiveMuted}{$+0.02$}} & \makebox[1.15cm][r]{\textcolor{AUCpositiveMuted}{$+1.02$}} & \makebox[1.15cm][r]{\textcolor{AUCpositiveMuted}{$+0.70$}} & \makebox[1.15cm][r]{\textcolor{AUCpositiveMuted}{$+0.04$}} & \makebox[1.15cm][r]{\textcolor{AUCnegativeMuted}{$-0.42$}} & \makebox[1.15cm][r]{\textcolor{AUCpositiveMuted}{$+0.18$}} & \makebox[1.15cm][r]{\textcolor{AUCpositiveMuted}{$+0.01$}} & \makebox[1.15cm][r]{\textcolor{AUCpositiveMuted}{$+0.01$}} & \makebox[1.15cm][r]{\textcolor{AUCnegativeMuted}{$-2.10$}} & \makebox[1.15cm][r]{\textcolor{AUCnegativeMuted}{$-0.74$}} & \makebox[1.15cm][r]{\textcolor{AUCpositiveMuted}{$+0.01$}} & \makebox[1.15cm][r]{\textcolor{AUCpositiveMuted}{$+1.35$}} & \makebox[1.15cm][r]{\textcolor{AUCpositiveMuted}{$+3.40$}} & \makebox[1.15cm][r]{\textcolor{AUCpositiveMuted}{$+0.09$}} & \makebox[1.15cm][r]{\textemdash} & \makebox[1.15cm][r]{\textemdash} & \makebox[1.15cm][r]{\textemdash} & \makebox[1.15cm][r]{\textemdash} & \makebox[1.15cm][r]{\textemdash} & \makebox[1.15cm][r]{\textemdash} & \makebox[1.15cm][r]{\textemdash} \\
\bottomrule
\end{tabular}%
}
\par\vspace{1em}
\centering
\setlength{\tabcolsep}{4pt}
\renewcommand{\arraystretch}{1.04}
\caption{Class-wise and overall AUC changes for VERA with Qwen2.5-VL-7B under \texttt{Orth.} intervention.}
\label{tab:vera_qwen_both_orth}
\resizebox{\linewidth}{!}{%
\begin{tabular}{@{}p{5.2cm}*{13}{r}|r|*{6}{r}|r@{}}
\toprule
& \multicolumn{14}{c}{\textbf{UCF-Crime}} & \multicolumn{7}{c}{\textbf{XD-Violence}} \\
\cmidrule(lr){2-15}\cmidrule(l){16-22}
Feature category & Abu. & Arr. & Ars. & Ass. & Bur. & Exp. & Fig. & Road. & Rob. & Sho. & Shop. & Ste. & Van. & \textbf{All} & Abu. & Car. & Exp. & Fig. & Riot & Sho. & \textbf{All} \\
\midrule
Baseline AUC (\%) & 49.91 & 70.67 & 64.74 & 57.30 & 53.70 & 87.30 & 71.28 & 81.26 & 71.00 & 66.51 & 49.90 & 76.88 & 58.59 & 63.36 & 83.81 & 72.83 & 87.48 & 73.95 & 72.13 & 78.60 & 71.13 \\
\midrule
\multicolumn{22}{l}{\textbf{Good (UCF-Crime anchors)}} \\
Abuse & \makebox[1.15cm][r]{\textcolor{AUCpositiveMuted}{$+0.01$}} & \makebox[1.15cm][r]{\textcolor{AUCpositiveMuted}{$+1.00$}} & \makebox[1.15cm][r]{\textcolor{AUCpositiveMuted}{$+0.69$}} & \makebox[1.15cm][r]{\textcolor{AUCpositiveMuted}{$+0.90$}} & \makebox[1.15cm][r]{\textcolor{AUCnegativeMuted}{$-0.96$}} & \makebox[1.15cm][r]{\textcolor{AUCpositiveMuted}{$+0.02$}} & \makebox[1.15cm][r]{\textcolor{AUCnegativeMuted}{$-0.01$}} & \makebox[1.15cm][r]{\textcolor{AUCpositiveMuted}{$+0.01$}} & \makebox[1.15cm][r]{\textcolor{AUCpositive}{$+2.08$}} & \makebox[1.15cm][r]{\textcolor{AUCpositive}{$+1.00$}} & \makebox[1.15cm][r]{\textcolor{AUCnegativeMuted}{$-0.01$}} & \makebox[1.15cm][r]{\textcolor{AUCnegativeMuted}{$-1.25$}} & \makebox[1.15cm][r]{\textcolor{AUCpositiveMuted}{$+3.39$}} & \makebox[1.15cm][r]{\textcolor{AUCpositiveMuted}{$+0.25$}} & \makebox[1.15cm][r]{\textemdash} & \makebox[1.15cm][r]{\textemdash} & \makebox[1.15cm][r]{\textemdash} & \makebox[1.15cm][r]{\textemdash} & \makebox[1.15cm][r]{\textemdash} & \makebox[1.15cm][r]{\textemdash} & \makebox[1.15cm][r]{\textemdash} \\
\bottomrule
\end{tabular}%
}
\end{table}
\clearpage
\begin{table}[p]
\centering
\setlength{\tabcolsep}{4pt}
\renewcommand{\arraystretch}{1.04}
\caption{Class-wise and overall AUC changes for HeadHunt-VAD under \texttt{x-10} intervention.}
\label{tab:hh_both_xneg10}
% NOTE [2026-11-23]: rows ending in "% old-setting delta" are provisional (old 1% HeadHunt/SteerVAD pipeline, cond - its own base); replace when the official-setting redo finishes.
\resizebox{\linewidth}{!}{%
\begin{tabular}{@{}p{5.2cm}*{13}{r}|r|*{6}{r}|r@{}}
\toprule
& \multicolumn{14}{c}{\textbf{UCF-Crime}} & \multicolumn{7}{c}{\textbf{XD-Violence}} \\
\cmidrule(lr){2-15}\cmidrule(l){16-22}
Feature category & Abu. & Arr. & Ars. & Ass. & Bur. & Exp. & Fig. & Road. & Rob. & Sho. & Shop. & Ste. & Van. & \textbf{All} & Abu. & Car. & Exp. & Fig. & Riot & Sho. & \textbf{All} \\
\midrule
Baseline AUC (\%) & 68.49 & 92.54 & 76.91 & 91.66 & 87.38 & 81.58 & 95.65 & 94.58 & 96.83 & 93.82 & 87.36 & 97.54 & 90.30 & 82.07 & 99.32 & 96.20 & 98.33 & 98.47 & 98.74 & 98.06 & 94.79 \\
\midrule
\multicolumn{22}{l}{\textbf{Good (UCF-Crime anchors)}} \\
Abuse & \makebox[1.15cm][r]{\textcolor{AUCnegativeMuted}{$-1.09$}} & \makebox[1.15cm][r]{\textcolor{AUCnegative}{$-1.09$}} & \makebox[1.15cm][r]{\textcolor{AUCpositiveMuted}{$+0.41$}} & \makebox[1.15cm][r]{\textcolor{AUCpositiveMuted}{$+0.13$}} & \makebox[1.15cm][r]{\textcolor{AUCnegative}{$-1.36$}} & \makebox[1.15cm][r]{\textcolor{AUCpositiveMuted}{$+0.31$}} & \makebox[1.15cm][r]{\textcolor{AUCnegative}{$-1.23$}} & \makebox[1.15cm][r]{\textcolor{AUCpositiveMuted}{$+0.29$}} & \makebox[1.15cm][r]{\textcolor{AUCpositiveMuted}{$+0.10$}} & \makebox[1.15cm][r]{\textcolor{AUCnegativeMuted}{$-0.35$}} & \makebox[1.15cm][r]{\textcolor{AUCpositiveMuted}{$+0.13$}} & \makebox[1.15cm][r]{\textcolor{AUCnegativeMuted}{$-0.08$}} & \makebox[1.15cm][r]{\textcolor{AUCnegativeMuted}{$-0.20$}} & \makebox[1.15cm][r]{\textcolor{AUCnegativeMuted}{$-0.40$}} & \makebox[1.15cm][r]{\textemdash} & \makebox[1.15cm][r]{\textemdash} & \makebox[1.15cm][r]{\textemdash} & \makebox[1.15cm][r]{\textemdash} & \makebox[1.15cm][r]{\textemdash} & \makebox[1.15cm][r]{\textemdash} & \makebox[1.15cm][r]{\textemdash} \\
\bottomrule
\end{tabular}%
}
\par\vspace{1em}
\centering
\setlength{\tabcolsep}{4pt}
\renewcommand{\arraystretch}{1.04}
\caption{Class-wise and overall AUC changes for HeadHunt-VAD under \texttt{x0} intervention.}
\label{tab:hh_both_x0}
\resizebox{\linewidth}{!}{%
\begin{tabular}{@{}p{5.2cm}*{13}{r}|r|*{6}{r}|r@{}}
\toprule
& \multicolumn{14}{c}{\textbf{UCF-Crime}} & \multicolumn{7}{c}{\textbf{XD-Violence}} \\
\cmidrule(lr){2-15}\cmidrule(l){16-22}
Feature category & Abu. & Arr. & Ars. & Ass. & Bur. & Exp. & Fig. & Road. & Rob. & Sho. & Shop. & Ste. & Van. & \textbf{All} & Abu. & Car. & Exp. & Fig. & Riot & Sho. & \textbf{All} \\
\midrule
Baseline AUC (\%) & 68.49 & 92.54 & 76.91 & 91.66 & 87.38 & 81.58 & 95.65 & 94.58 & 96.83 & 93.82 & 87.36 & 97.54 & 90.30 & 82.07 & 99.32 & 96.20 & 98.33 & 98.47 & 98.74 & 98.06 & 94.79 \\
\midrule
\multicolumn{22}{l}{\textbf{Good (UCF-Crime anchors)}} \\
Abuse & \makebox[1.15cm][r]{\textcolor{AUCpositiveMuted}{$+0.11$}} & \makebox[1.15cm][r]{\textcolor{AUCnegativeMuted}{$-0.21$}} & \makebox[1.15cm][r]{\textcolor{AUCpositiveMuted}{$+0.04$}} & \makebox[1.15cm][r]{\textcolor{AUCnegativeMuted}{$-0.01$}} & \makebox[1.15cm][r]{\textcolor{AUCnegativeMuted}{$-0.04$}} & \makebox[1.15cm][r]{\textcolor{AUCnegativeMuted}{$-0.01$}} & \makebox[1.15cm][r]{\textcolor{AUCnegativeMuted}{$-0.02$}} & \makebox[1.15cm][r]{\textcolor{AUCpositiveMuted}{$+0.01$}} & \makebox[1.15cm][r]{\textcolor{AUCzero}{$0.00$}} & \makebox[1.15cm][r]{\textcolor{AUCnegativeMuted}{$-0.05$}} & \makebox[1.15cm][r]{\textcolor{AUCpositiveMuted}{$+0.04$}} & \makebox[1.15cm][r]{\textcolor{AUCpositiveMuted}{$+0.06$}} & \makebox[1.15cm][r]{\textcolor{AUCpositiveMuted}{$+0.09$}} & \makebox[1.15cm][r]{\textcolor{AUCnegativeMuted}{$-0.02$}} & \makebox[1.15cm][r]{\textemdash} & \makebox[1.15cm][r]{\textemdash} & \makebox[1.15cm][r]{\textemdash} & \makebox[1.15cm][r]{\textemdash} & \makebox[1.15cm][r]{\textemdash} & \makebox[1.15cm][r]{\textemdash} & \makebox[1.15cm][r]{\textemdash} \\
\bottomrule
\end{tabular}%
}
\end{table}
\clearpage
\begin{table}[p]
\centering
\setlength{\tabcolsep}{4pt}
\renewcommand{\arraystretch}{1.04}
\caption{Class-wise and overall AUC changes for HeadHunt-VAD under \texttt{Orth.} intervention.}
\label{tab:hh_both_orth}
% NOTE [2026-11-23]: rows ending in "% old-setting delta" are provisional (old 1% HeadHunt/SteerVAD pipeline, cond - its own base); replace when the official-setting redo finishes.
\resizebox{\linewidth}{!}{%
\begin{tabular}{@{}p{5.2cm}*{13}{r}|r|*{6}{r}|r@{}}
\toprule
& \multicolumn{14}{c}{\textbf{UCF-Crime}} & \multicolumn{7}{c}{\textbf{XD-Violence}} \\
\cmidrule(lr){2-15}\cmidrule(l){16-22}
Feature category & Abu. & Arr. & Ars. & Ass. & Bur. & Exp. & Fig. & Road. & Rob. & Sho. & Shop. & Ste. & Van. & \textbf{All} & Abu. & Car. & Exp. & Fig. & Riot & Sho. & \textbf{All} \\
\midrule
Baseline AUC (\%) & 68.49 & 92.54 & 76.91 & 91.66 & 87.38 & 81.58 & 95.65 & 94.58 & 96.83 & 93.82 & 87.36 & 97.54 & 90.30 & 82.07 & 99.32 & 96.20 & 98.33 & 98.47 & 98.74 & 98.06 & 94.79 \\
\midrule
\multicolumn{22}{l}{\textbf{Good (UCF-Crime anchors)}} \\
Abuse & \makebox[1.15cm][r]{\textcolor{AUCnegativeMuted}{$-0.39$}} & \makebox[1.15cm][r]{\textcolor{AUCnegativeMuted}{$-0.23$}} & \makebox[1.15cm][r]{\textcolor{AUCpositiveMuted}{$+0.82$}} & \makebox[1.15cm][r]{\textcolor{AUCpositiveMuted}{$+0.22$}} & \makebox[1.15cm][r]{\textcolor{AUCpositiveMuted}{$+0.10$}} & \makebox[1.15cm][r]{\textcolor{AUCpositiveMuted}{$+0.19$}} & \makebox[1.15cm][r]{\textcolor{AUCnegativeMuted}{$-0.03$}} & \makebox[1.15cm][r]{\textcolor{AUCpositiveMuted}{$+0.07$}} & \makebox[1.15cm][r]{\textcolor{AUCpositiveMuted}{$+0.01$}} & \makebox[1.15cm][r]{\textcolor{AUCnegativeMuted}{$-0.01$}} & \makebox[1.15cm][r]{\textcolor{AUCpositiveMuted}{$+0.24$}} & \makebox[1.15cm][r]{\textcolor{AUCnegativeMuted}{$-0.03$}} & \makebox[1.15cm][r]{\textcolor{AUCpositiveMuted}{$+0.17$}} & \makebox[1.15cm][r]{\textcolor{AUCpositiveMuted}{$+0.11$}} & \makebox[1.15cm][r]{\textemdash} & \makebox[1.15cm][r]{\textemdash} & \makebox[1.15cm][r]{\textemdash} & \makebox[1.15cm][r]{\textemdash} & \makebox[1.15cm][r]{\textemdash} & \makebox[1.15cm][r]{\textemdash} & \makebox[1.15cm][r]{\textemdash} \\
\bottomrule
\end{tabular}%
}
\par\vspace{1em}
\centering
\setlength{\tabcolsep}{4pt}
\renewcommand{\arraystretch}{1.04}
\caption{Class-wise and overall AUC changes for SteerVAD under \texttt{x-10} intervention.}
\label{tab:sv_both_xneg10}
% NOTE [2026-11-23]: rows ending in "% old-setting delta" are provisional (old 1% HeadHunt/SteerVAD pipeline, cond - its own base); replace when the official-setting redo finishes.
\resizebox{\linewidth}{!}{%
\begin{tabular}{@{}p{5.2cm}*{13}{r}|r|*{6}{r}|r@{}}
\toprule
& \multicolumn{14}{c}{\textbf{UCF-Crime}} & \multicolumn{7}{c}{\textbf{XD-Violence}} \\
\cmidrule(lr){2-15}\cmidrule(l){16-22}
Feature category & Abu. & Arr. & Ars. & Ass. & Bur. & Exp. & Fig. & Road. & Rob. & Sho. & Shop. & Ste. & Van. & \textbf{All} & Abu. & Car. & Exp. & Fig. & Riot & Sho. & \textbf{All} \\
\midrule
Baseline AUC (\%) & 82.83 & 95.65 & 73.68 & 95.22 & 78.09 & 91.15 & 90.40 & 89.75 & 95.43 & 88.65 & 77.27 & 83.57 & 87.33 & 77.52 & 94.65 & 95.05 & 96.61 & 94.20 & 95.44 & 96.25 & 90.23 \\
\midrule
\multicolumn{22}{l}{\textbf{Good (UCF-Crime anchors)}} \\
Abuse & \makebox[1.15cm][r]{\textcolor{AUCnegative}{$-5.25$}} & \makebox[1.15cm][r]{\textcolor{AUCpositiveMuted}{$+0.04$}} & \makebox[1.15cm][r]{\textcolor{AUCnegativeMuted}{$-0.74$}} & \makebox[1.15cm][r]{\textcolor{AUCpositiveMuted}{$+0.03$}} & \makebox[1.15cm][r]{\textcolor{AUCnegativeMuted}{$-1.14$}} & \makebox[1.15cm][r]{\textcolor{AUCpositiveMuted}{$+0.10$}} & \makebox[1.15cm][r]{\textcolor{AUCnegative}{$-1.22$}} & \makebox[1.15cm][r]{\textcolor{AUCnegativeMuted}{$-0.28$}} & \makebox[1.15cm][r]{\textcolor{AUCnegativeMuted}{$-0.20$}} & \makebox[1.15cm][r]{\textcolor{AUCnegativeMuted}{$-0.93$}} & \makebox[1.15cm][r]{\textcolor{AUCpositiveMuted}{$+0.23$}} & \makebox[1.15cm][r]{\textcolor{AUCnegativeMuted}{$-1.29$}} & \makebox[1.15cm][r]{\textcolor{AUCpositiveMuted}{$+0.18$}} & \makebox[1.15cm][r]{\textcolor{AUCnegativeMuted}{$-0.44$}} & \makebox[1.15cm][r]{\textemdash} & \makebox[1.15cm][r]{\textemdash} & \makebox[1.15cm][r]{\textemdash} & \makebox[1.15cm][r]{\textemdash} & \makebox[1.15cm][r]{\textemdash} & \makebox[1.15cm][r]{\textemdash} & \makebox[1.15cm][r]{\textemdash} \\
\bottomrule
\end{tabular}%
}
\end{table}
\clearpage
\begin{table}[p]
\centering
\setlength{\tabcolsep}{4pt}
\renewcommand{\arraystretch}{1.04}
\caption{Class-wise and overall AUC changes for SteerVAD under \texttt{x0} intervention.}
\label{tab:sv_both_x0}
\resizebox{\linewidth}{!}{%
\begin{tabular}{@{}p{5.2cm}*{13}{r}|r|*{6}{r}|r@{}}
\toprule
& \multicolumn{14}{c}{\textbf{UCF-Crime}} & \multicolumn{7}{c}{\textbf{XD-Violence}} \\
\cmidrule(lr){2-15}\cmidrule(l){16-22}
Feature category & Abu. & Arr. & Ars. & Ass. & Bur. & Exp. & Fig. & Road. & Rob. & Sho. & Shop. & Ste. & Van. & \textbf{All} & Abu. & Car. & Exp. & Fig. & Riot & Sho. & \textbf{All} \\
\midrule
Baseline AUC (\%) & 82.83 & 95.65 & 73.68 & 95.22 & 78.09 & 91.15 & 90.40 & 89.75 & 95.43 & 88.65 & 77.27 & 83.57 & 87.33 & 77.52 & 94.65 & 95.05 & 96.61 & 94.20 & 95.44 & 96.25 & 90.23 \\
\midrule
\multicolumn{22}{l}{\textbf{Good (UCF-Crime anchors)}} \\
Abuse & \makebox[1.15cm][r]{\textcolor{AUCpositiveMuted}{$+0.52$}} & \makebox[1.15cm][r]{\textcolor{AUCnegativeMuted}{$-0.01$}} & \makebox[1.15cm][r]{\textcolor{AUCnegativeMuted}{$-0.14$}} & \makebox[1.15cm][r]{\textcolor{AUCpositiveMuted}{$+0.18$}} & \makebox[1.15cm][r]{\textcolor{AUCnegativeMuted}{$-0.17$}} & \makebox[1.15cm][r]{\textcolor{AUCpositiveMuted}{$+0.04$}} & \makebox[1.15cm][r]{\textcolor{AUCnegativeMuted}{$-0.04$}} & \makebox[1.15cm][r]{\textcolor{AUCpositiveMuted}{$+0.06$}} & \makebox[1.15cm][r]{\textcolor{AUCpositiveMuted}{$+0.31$}} & \makebox[1.15cm][r]{\textcolor{AUCnegativeMuted}{$-0.15$}} & \makebox[1.15cm][r]{\textcolor{AUCpositiveMuted}{$+0.28$}} & \makebox[1.15cm][r]{\textcolor{AUCnegativeMuted}{$-0.17$}} & \makebox[1.15cm][r]{\textcolor{AUCnegativeMuted}{$-0.19$}} & \makebox[1.15cm][r]{\textcolor{AUCnegativeMuted}{$-0.05$}} & \makebox[1.15cm][r]{\textemdash} & \makebox[1.15cm][r]{\textemdash} & \makebox[1.15cm][r]{\textemdash} & \makebox[1.15cm][r]{\textemdash} & \makebox[1.15cm][r]{\textemdash} & \makebox[1.15cm][r]{\textemdash} & \makebox[1.15cm][r]{\textemdash} \\
\bottomrule
\end{tabular}%
}
\par\vspace{1em}
\centering
\setlength{\tabcolsep}{4pt}
\renewcommand{\arraystretch}{1.04}
\caption{Class-wise and overall AUC changes for SteerVAD under \texttt{Orth.} intervention.}
\label{tab:sv_both_orth}
% NOTE [2026-11-23]: rows ending in "% old-setting delta" are provisional (old 1% HeadHunt/SteerVAD pipeline, cond - its own base); replace when the official-setting redo finishes.
\resizebox{\linewidth}{!}{%
\begin{tabular}{@{}p{5.2cm}*{13}{r}|r|*{6}{r}|r@{}}
\toprule
& \multicolumn{14}{c}{\textbf{UCF-Crime}} & \multicolumn{7}{c}{\textbf{XD-Violence}} \\
\cmidrule(lr){2-15}\cmidrule(l){16-22}
Feature category & Abu. & Arr. & Ars. & Ass. & Bur. & Exp. & Fig. & Road. & Rob. & Sho. & Shop. & Ste. & Van. & \textbf{All} & Abu. & Car. & Exp. & Fig. & Riot & Sho. & \textbf{All} \\
\midrule
Baseline AUC (\%) & 82.83 & 95.65 & 73.68 & 95.22 & 78.09 & 91.15 & 90.40 & 89.75 & 95.43 & 88.65 & 77.27 & 83.57 & 87.33 & 77.52 & 94.65 & 95.05 & 96.61 & 94.20 & 95.44 & 96.25 & 90.23 \\
\midrule
\multicolumn{22}{l}{\textbf{Good (UCF-Crime anchors)}} \\
Abuse & \makebox[1.15cm][r]{\textcolor{AUCnegativeMuted}{$-3.13$}} & \makebox[1.15cm][r]{\textcolor{AUCnegativeMuted}{$-0.03$}} & \makebox[1.15cm][r]{\textcolor{AUCnegativeMuted}{$-0.07$}} & \makebox[1.15cm][r]{\textcolor{AUCpositiveMuted}{$+0.05$}} & \makebox[1.15cm][r]{\textcolor{AUCpositiveMuted}{$+0.06$}} & \makebox[1.15cm][r]{\textcolor{AUCnegativeMuted}{$-0.02$}} & \makebox[1.15cm][r]{\textcolor{AUCnegativeMuted}{$-0.15$}} & \makebox[1.15cm][r]{\textcolor{AUCnegativeMuted}{$-0.11$}} & \makebox[1.15cm][r]{\textcolor{AUCnegativeMuted}{$-0.12$}} & \makebox[1.15cm][r]{\textcolor{AUCnegativeMuted}{$-0.59$}} & \makebox[1.15cm][r]{\textcolor{AUCpositiveMuted}{$+0.03$}} & \makebox[1.15cm][r]{\textcolor{AUCnegativeMuted}{$-0.37$}} & \makebox[1.15cm][r]{\textcolor{AUCpositiveMuted}{$+0.37$}} & \makebox[1.15cm][r]{\textcolor{AUCnegativeMuted}{$-0.07$}} & \makebox[1.15cm][r]{\textemdash} & \makebox[1.15cm][r]{\textemdash} & \makebox[1.15cm][r]{\textemdash} & \makebox[1.15cm][r]{\textemdash} & \makebox[1.15cm][r]{\textemdash} & \makebox[1.15cm][r]{\textemdash} & \makebox[1.15cm][r]{\textemdash} \\
\bottomrule
\end{tabular}%
}
\end{table}
\clearpage
\begin{table}[p]
\centering
\setlength{\tabcolsep}{4pt}
\renewcommand{\arraystretch}{1.04}
\caption{Class-wise and overall AUC changes for CoReVAD under \texttt{x-10} intervention.}
\label{tab:corevad_both_xneg10}
\resizebox{\linewidth}{!}{%
\begin{tabular}{@{}p{5.2cm}*{13}{r}|r|*{6}{r}|r@{}}
\toprule
& \multicolumn{14}{c}{\textbf{UCF-Crime}} & \multicolumn{7}{c}{\textbf{XD-Violence}} \\
\cmidrule(lr){2-15}\cmidrule(l){16-22}
Feature category & Abu. & Arr. & Ars. & Ass. & Bur. & Exp. & Fig. & Road. & Rob. & Sho. & Shop. & Ste. & Van. & \textbf{All} & Abu. & Car. & Exp. & Fig. & Riot & Sho. & \textbf{All} \\
\midrule
Baseline AUC (\%) & 78.74 & 99.26 & 62.99 & 99.05 & 82.81 & 90.39 & 99.29 & 82.08 & 79.25 & 91.57 & 80.28 & 89.67 & 96.13 & 78.93 & 97.90 & 82.27 & 94.32 & 95.86 & 97.83 & 96.77 & 90.20 \\
\midrule
\multicolumn{22}{l}{\textbf{Good (UCF-Crime anchors)}} \\
Abuse & \makebox[1.15cm][r]{\textcolor{AUCnegativeMuted}{$-0.36$}} & \makebox[1.15cm][r]{\textcolor{AUCnegativeMuted}{$-0.09$}} & \makebox[1.15cm][r]{\textcolor{AUCpositiveMuted}{$+1.18$}} & \makebox[1.15cm][r]{\textcolor{AUCpositiveMuted}{$+0.01$}} & \makebox[1.15cm][r]{\textcolor{AUCnegativeMuted}{$-0.80$}} & \makebox[1.15cm][r]{\textcolor{AUCpositiveMuted}{$+1.32$}} & \makebox[1.15cm][r]{\textcolor{AUCnegativeMuted}{$-0.19$}} & \makebox[1.15cm][r]{\textcolor{AUCnegativeMuted}{$-0.23$}} & \makebox[1.15cm][r]{\textcolor{AUCnegativeMuted}{$-0.11$}} & \makebox[1.15cm][r]{\textcolor{AUCpositiveMuted}{$+1.84$}} & \makebox[1.15cm][r]{\textcolor{AUCnegative}{$-12.00$}} & \makebox[1.15cm][r]{\textcolor{AUCpositiveMuted}{$+9.07$}} & \makebox[1.15cm][r]{\textcolor{AUCnegativeMuted}{$-0.14$}} & \makebox[1.15cm][r]{\textcolor{AUCnegativeMuted}{$-0.05$}} & \makebox[1.15cm][r]{\textemdash} & \makebox[1.15cm][r]{\textemdash} & \makebox[1.15cm][r]{\textemdash} & \makebox[1.15cm][r]{\textemdash} & \makebox[1.15cm][r]{\textemdash} & \makebox[1.15cm][r]{\textemdash} & \makebox[1.15cm][r]{\textemdash} \\
\bottomrule
\end{tabular}%
}
\par\vspace{1em}
\centering
\setlength{\tabcolsep}{4pt}
\renewcommand{\arraystretch}{1.04}
\caption{Class-wise and overall AUC changes for CoReVAD under \texttt{x0} intervention.}
\label{tab:corevad_both_x0}
\resizebox{\linewidth}{!}{%
\begin{tabular}{@{}p{5.2cm}*{13}{r}|r|*{6}{r}|r@{}}
\toprule
& \multicolumn{14}{c}{\textbf{UCF-Crime}} & \multicolumn{7}{c}{\textbf{XD-Violence}} \\
\cmidrule(lr){2-15}\cmidrule(l){16-22}
Feature category & Abu. & Arr. & Ars. & Ass. & Bur. & Exp. & Fig. & Road. & Rob. & Sho. & Shop. & Ste. & Van. & \textbf{All} & Abu. & Car. & Exp. & Fig. & Riot & Sho. & \textbf{All} \\
\midrule
Baseline AUC (\%) & 78.74 & 99.26 & 62.99 & 99.05 & 82.81 & 90.39 & 99.29 & 82.08 & 79.25 & 91.57 & 80.28 & 89.67 & 96.13 & 78.93 & 97.90 & 82.27 & 94.32 & 95.86 & 97.83 & 96.77 & 90.20 \\
\midrule
\multicolumn{22}{l}{\textbf{Good (UCF-Crime anchors)}} \\
Abuse & \makebox[1.15cm][r]{\textcolor{AUCnegativeMuted}{$-0.59$}} & \makebox[1.15cm][r]{\textcolor{AUCnegativeMuted}{$-0.11$}} & \makebox[1.15cm][r]{\textcolor{AUCpositiveMuted}{$+0.36$}} & \makebox[1.15cm][r]{\textcolor{AUCnegativeMuted}{$-3.22$}} & \makebox[1.15cm][r]{\textcolor{AUCnegativeMuted}{$-2.15$}} & \makebox[1.15cm][r]{\textcolor{AUCnegativeMuted}{$-0.40$}} & \makebox[1.15cm][r]{\textcolor{AUCnegativeMuted}{$-0.04$}} & \makebox[1.15cm][r]{\textcolor{AUCpositiveMuted}{$+0.57$}} & \makebox[1.15cm][r]{\textcolor{AUCnegativeMuted}{$-0.02$}} & \makebox[1.15cm][r]{\textcolor{AUCpositiveMuted}{$+0.10$}} & \makebox[1.15cm][r]{\textcolor{AUCpositiveMuted}{$+0.75$}} & \makebox[1.15cm][r]{\textcolor{AUCpositiveMuted}{$+9.01$}} & \makebox[1.15cm][r]{\textcolor{AUCnegativeMuted}{$-1.52$}} & \makebox[1.15cm][r]{\textcolor{AUCpositiveMuted}{$+0.19$}} & \makebox[1.15cm][r]{\textemdash} & \makebox[1.15cm][r]{\textemdash} & \makebox[1.15cm][r]{\textemdash} & \makebox[1.15cm][r]{\textemdash} & \makebox[1.15cm][r]{\textemdash} & \makebox[1.15cm][r]{\textemdash} & \makebox[1.15cm][r]{\textemdash} \\
\bottomrule
\end{tabular}%
}
\end{table}
\clearpage
\begin{table}[p]
\centering
\setlength{\tabcolsep}{4pt}
\renewcommand{\arraystretch}{1.04}
\caption{Class-wise and overall AUC changes for CoReVAD under \texttt{Orth.} intervention.}
\label{tab:corevad_both_orth}
\resizebox{\linewidth}{!}{%
\begin{tabular}{@{}p{5.2cm}*{13}{r}|r|*{6}{r}|r@{}}
\toprule
& \multicolumn{14}{c}{\textbf{UCF-Crime}} & \multicolumn{7}{c}{\textbf{XD-Violence}} \\
\cmidrule(lr){2-15}\cmidrule(l){16-22}
Feature category & Abu. & Arr. & Ars. & Ass. & Bur. & Exp. & Fig. & Road. & Rob. & Sho. & Shop. & Ste. & Van. & \textbf{All} & Abu. & Car. & Exp. & Fig. & Riot & Sho. & \textbf{All} \\
\midrule
Baseline AUC (\%) & 78.74 & 99.26 & 62.99 & 99.05 & 82.81 & 90.39 & 99.29 & 82.08 & 79.25 & 91.57 & 80.28 & 89.67 & 96.13 & 78.93 & 97.90 & 82.27 & 94.32 & 95.86 & 97.83 & 96.77 & 90.20 \\
\midrule
\multicolumn{22}{l}{\textbf{Good (UCF-Crime anchors)}} \\
Abuse & \makebox[1.15cm][r]{\textcolor{AUCpositiveMuted}{$+0.43$}} & \makebox[1.15cm][r]{\textcolor{AUCnegativeMuted}{$-0.24$}} & \makebox[1.15cm][r]{\textcolor{AUCpositiveMuted}{$+0.39$}} & \makebox[1.15cm][r]{\textcolor{AUCnegativeMuted}{$-1.02$}} & \makebox[1.15cm][r]{\textcolor{AUCnegativeMuted}{$-1.04$}} & \makebox[1.15cm][r]{\textcolor{AUCnegativeMuted}{$-0.25$}} & \makebox[1.15cm][r]{\textcolor{AUCpositiveMuted}{$+0.05$}} & \makebox[1.15cm][r]{\textcolor{AUCpositive}{$+1.40$}} & \makebox[1.15cm][r]{\textcolor{AUCpositiveMuted}{$+0.54$}} & \makebox[1.15cm][r]{\textcolor{AUCpositiveMuted}{$+0.43$}} & \makebox[1.15cm][r]{\textcolor{AUCpositiveMuted}{$+0.28$}} & \makebox[1.15cm][r]{\textcolor{AUCpositiveMuted}{$+8.60$}} & \makebox[1.15cm][r]{\textcolor{AUCnegativeMuted}{$-0.11$}} & \makebox[1.15cm][r]{\textcolor{AUCpositiveMuted}{$+0.42$}} & \makebox[1.15cm][r]{\textemdash} & \makebox[1.15cm][r]{\textemdash} & \makebox[1.15cm][r]{\textemdash} & \makebox[1.15cm][r]{\textemdash} & \makebox[1.15cm][r]{\textemdash} & \makebox[1.15cm][r]{\textemdash} & \makebox[1.15cm][r]{\textemdash} \\
\bottomrule
\end{tabular}%
}
\end{table}
\clearpage

\section{Additional Feature Analysis}

\begin{figure}[t]
    \centering
    \includegraphics[width=\linewidth]{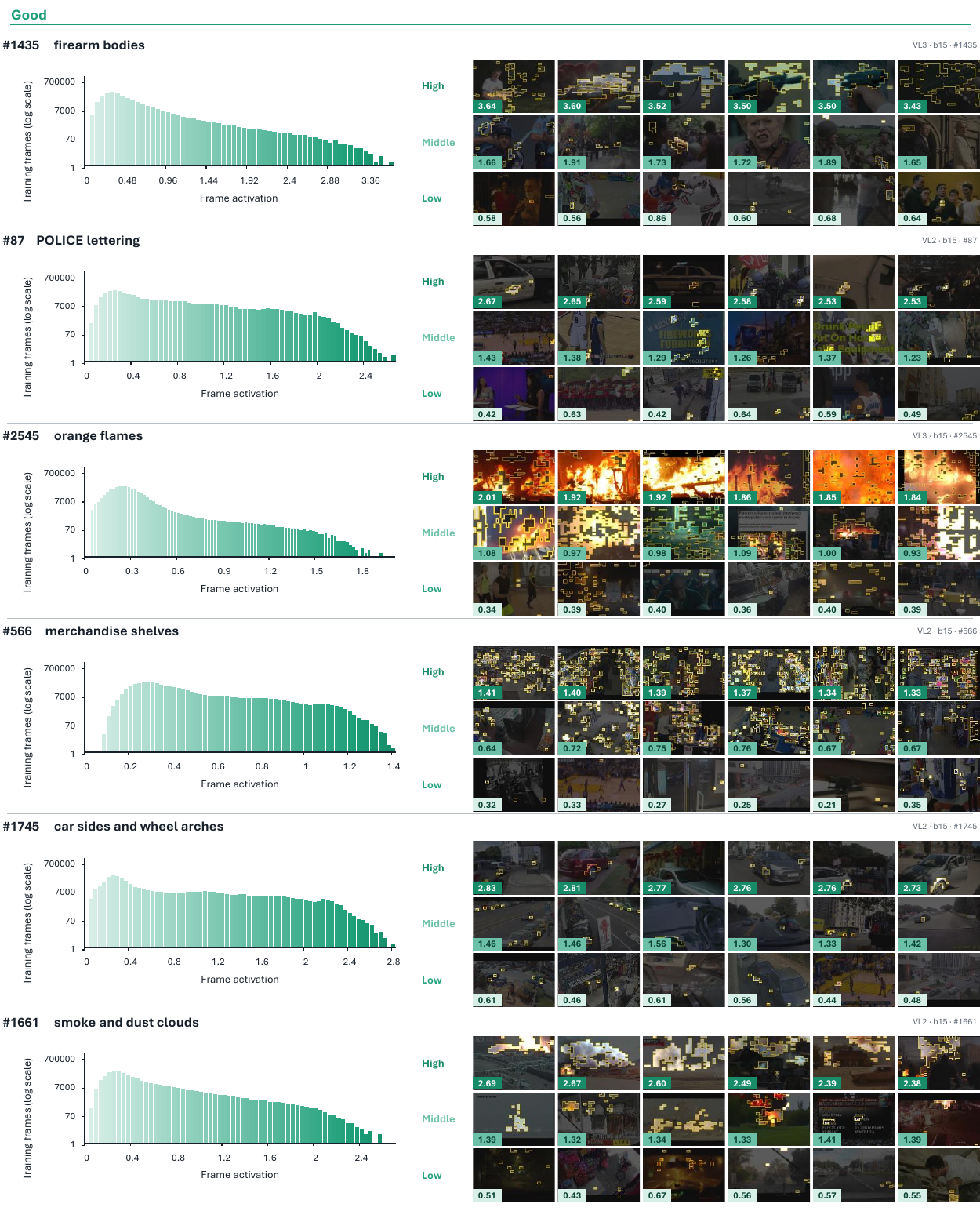}
    \caption{Activation distributions and example frames of Good features.}
    \label{fig:actdist_good}
\end{figure}

\begin{figure}[t]
    \centering
    \includegraphics[width=\linewidth]{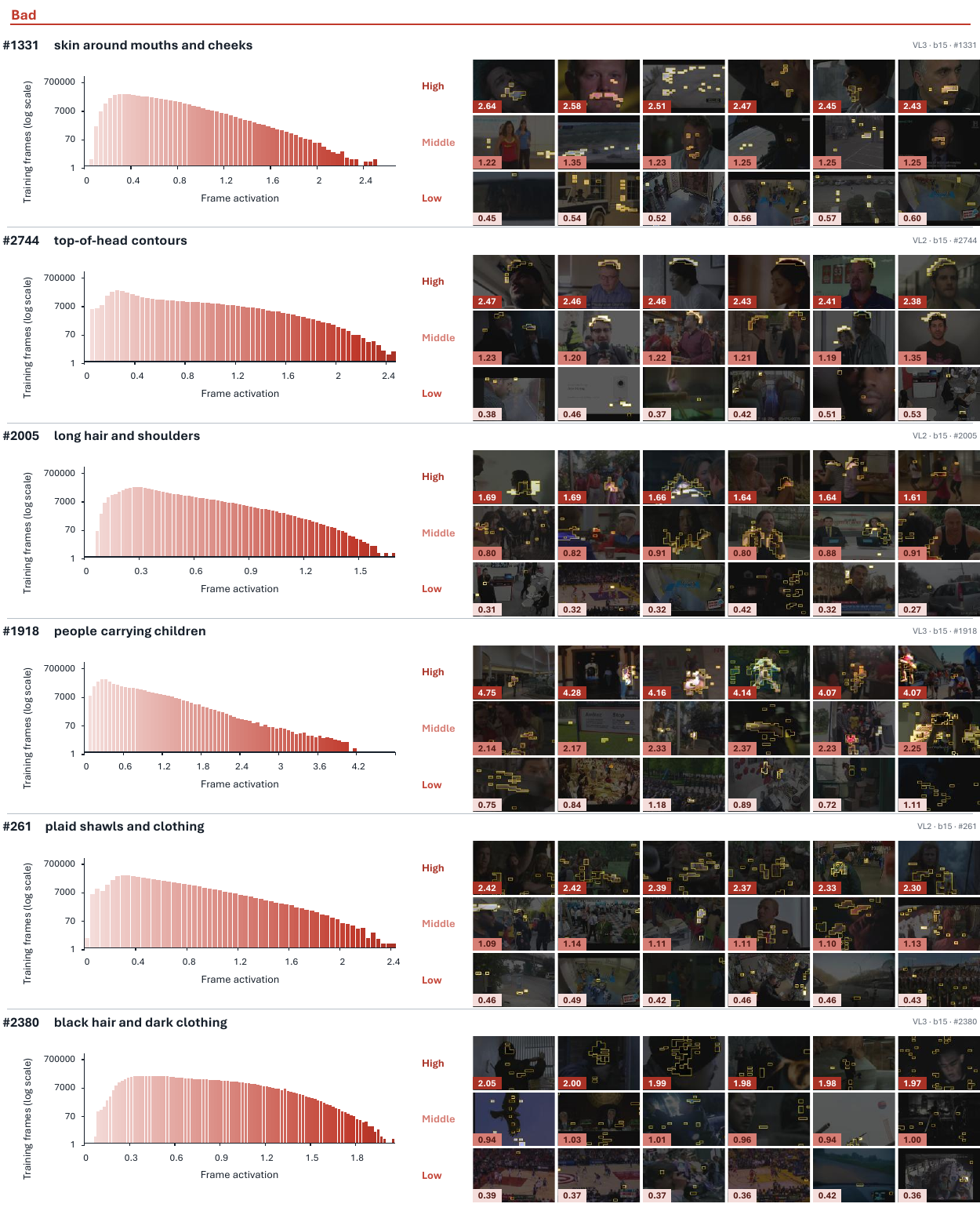}
    \caption{Activation distributions and example frames of Bad features.}
    \label{fig:actdist_bad}
\end{figure}

\begin{figure}[t]
    \centering
    \includegraphics[width=\linewidth]{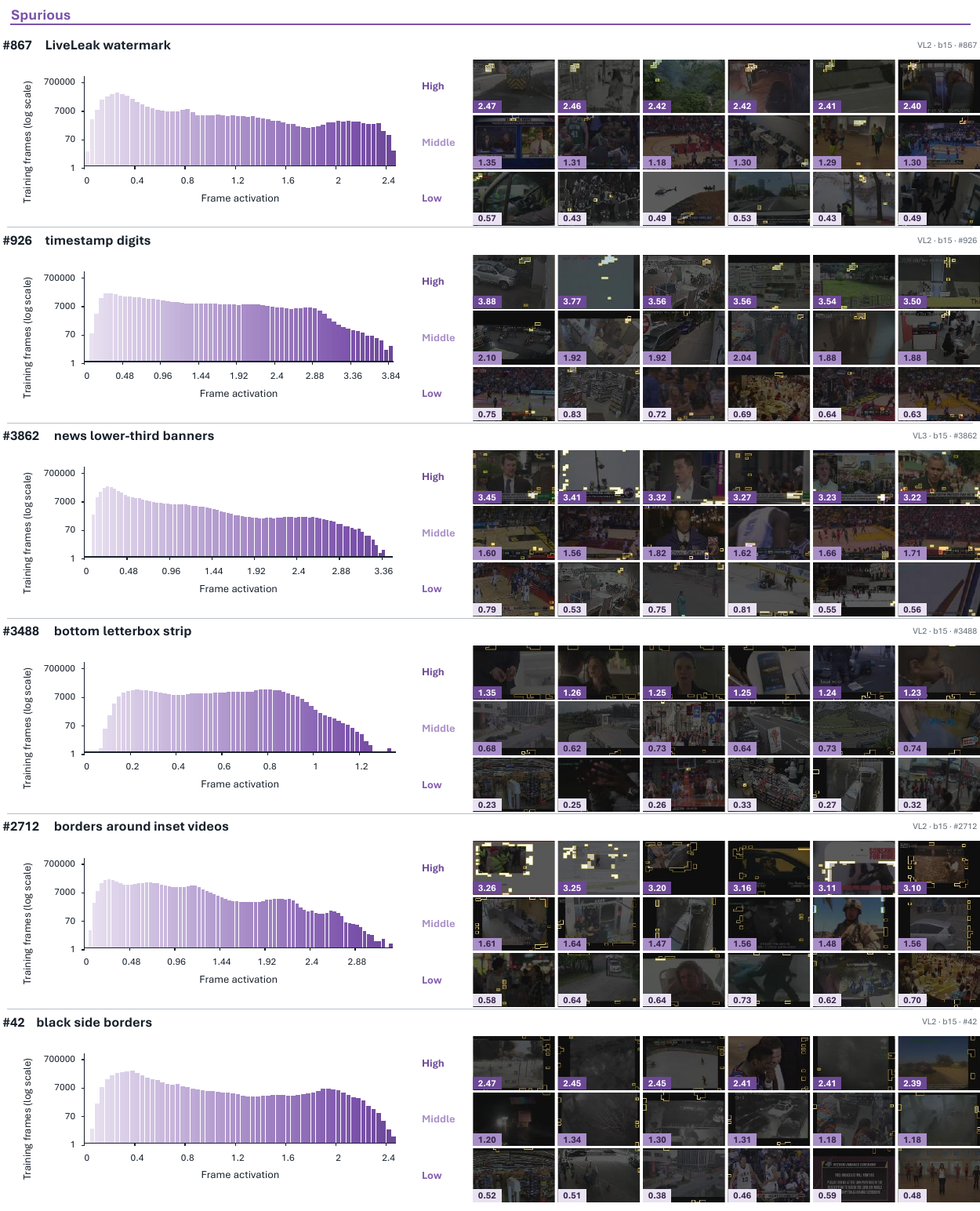}
    \caption{Activation distributions and example frames of Spurious features.}
    \label{fig:actdist_spurious}
\end{figure}

\crefrange{fig:actdist_good}{fig:actdist_spurious} show activation distributions. For each feature, we plot training-frame counts on a logarithmic scale and show six example frames. Each example is annotated with its frame activation value.

\begin{figure}[t]
    \centering
    \includegraphics[width=\linewidth]{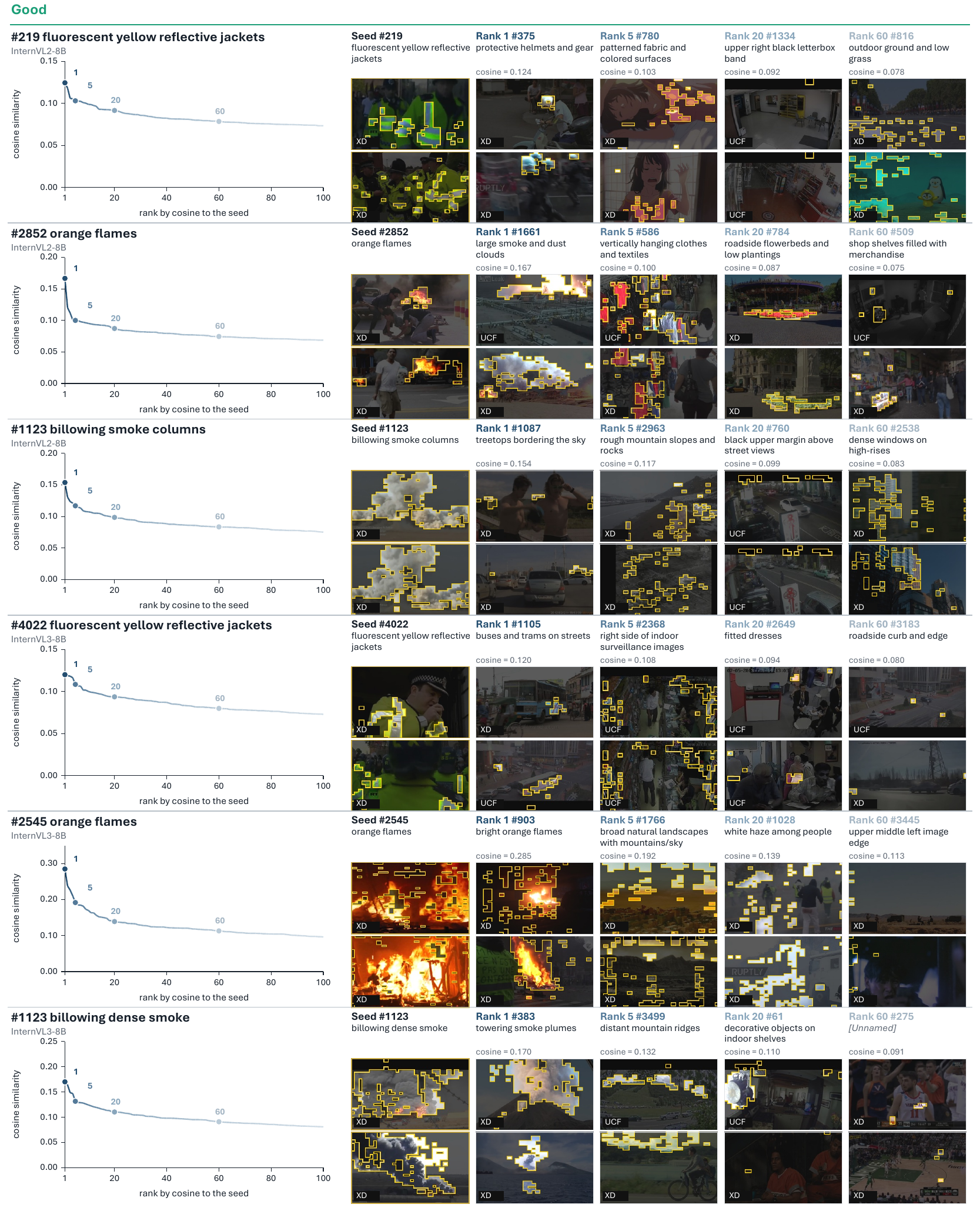}
    \caption{Decoder cosine neighborhoods of Good features.}
    \label{fig:cosine_good_1}
\end{figure}

\begin{figure}[t]
    \centering
    \includegraphics[width=\linewidth]{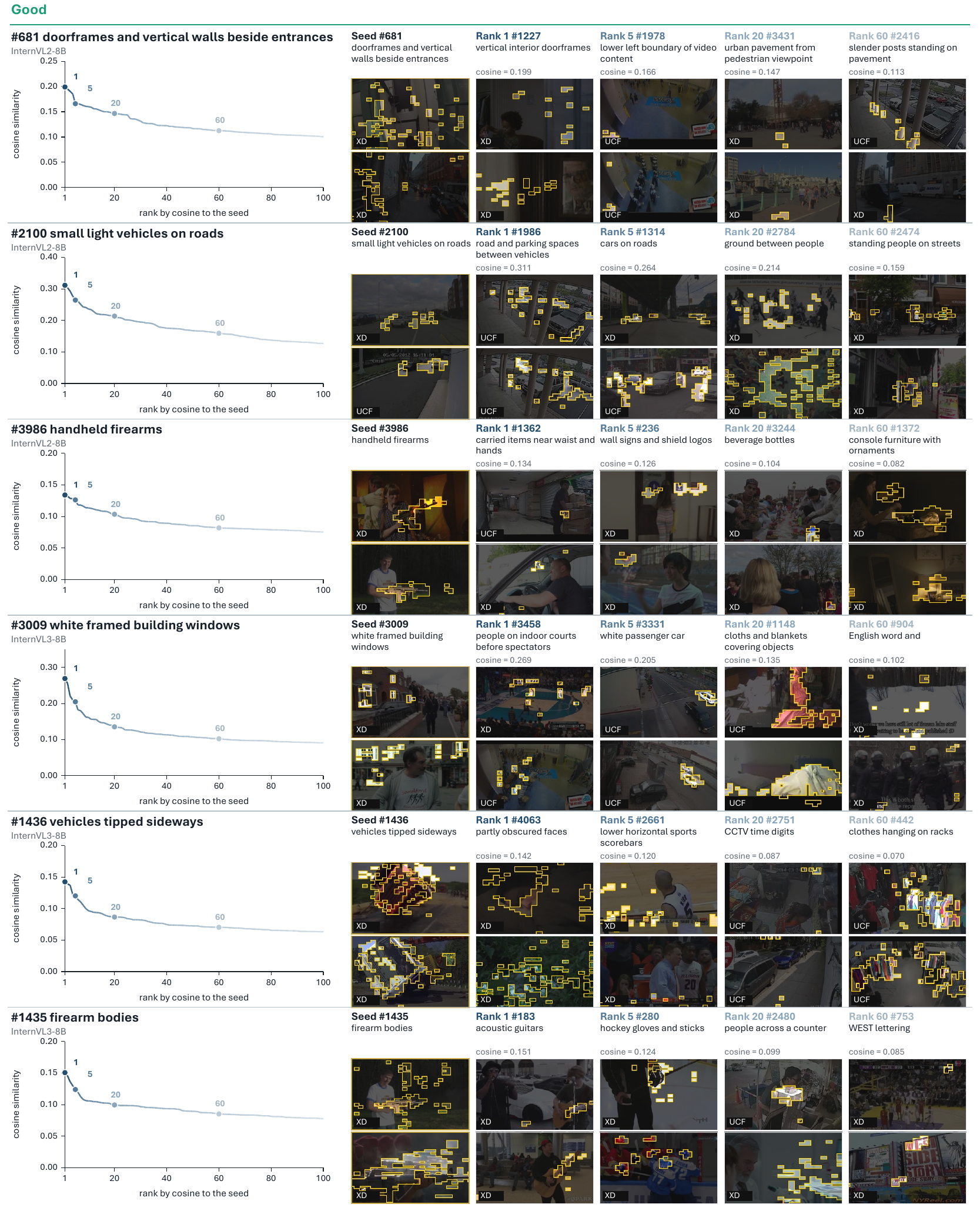}
    \caption{Decoder cosine neighborhoods of Good features.}
    \label{fig:cosine_good_2}
\end{figure}

\begin{figure}[t]
    \centering
    \includegraphics[width=\linewidth]{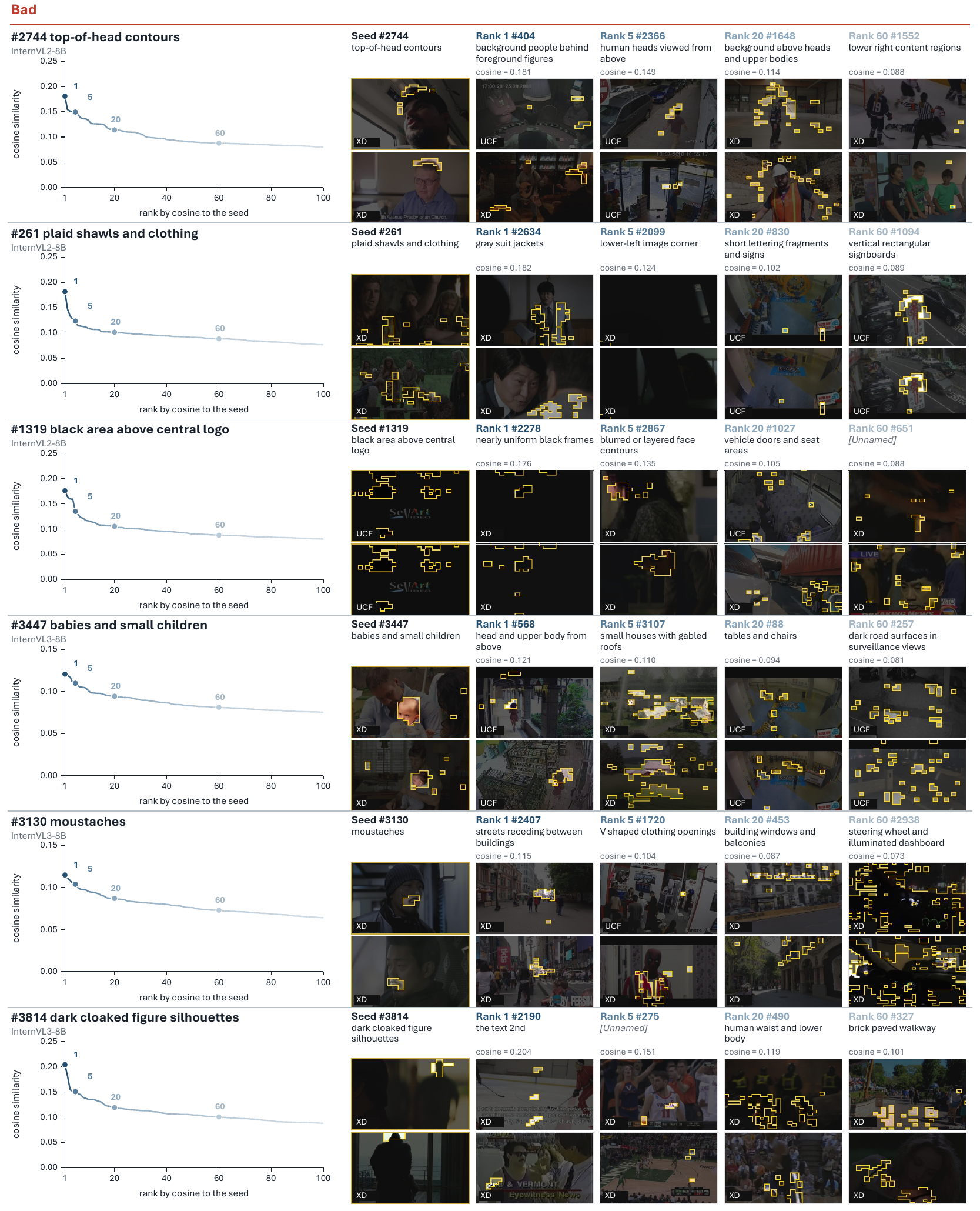}
    \caption{Decoder cosine neighborhoods of Bad features.}
    \label{fig:cosine_bad}
\end{figure}

\begin{figure}[t]
    \centering
    \includegraphics[width=\linewidth]{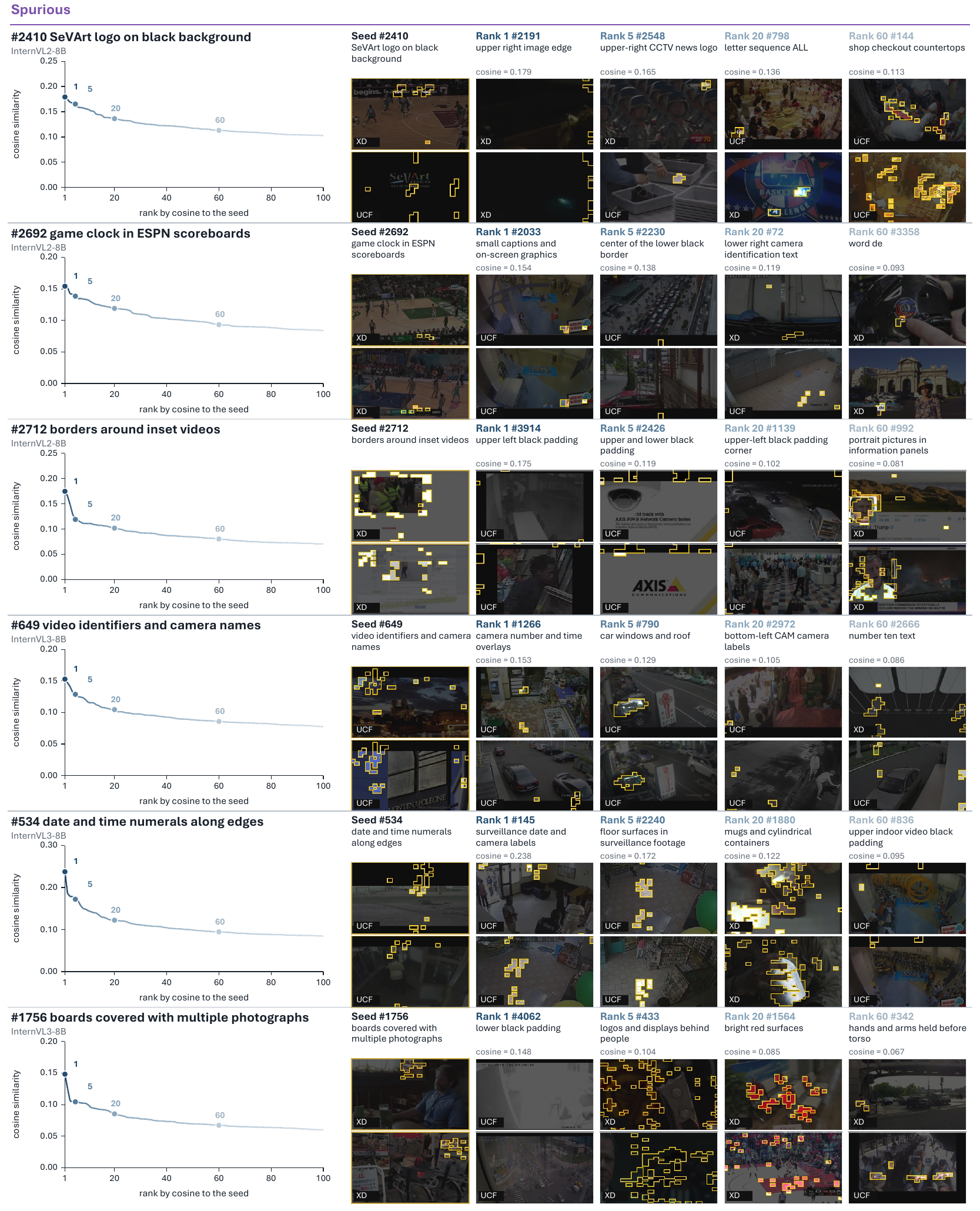}
    \caption{Decoder cosine neighborhoods of Spurious features.}
    \label{fig:cosine_spurious}
\end{figure}

\crefrange{fig:cosine_good_1}{fig:cosine_spurious} show decoder cosine neighborhoods. For each seed, we rank the remaining decoder directions by cosine similarity, plot the 100 nearest neighbors, and show two peak-activation training frames for the seed and neighbors at ranks 1, 5, 20, and 60. Features with higher decoder cosine similarity tend to respond to similar visual patterns, while those with lower similarity gradually shift toward different semantic content.

\begin{figure}[t]
    \centering
    \includegraphics[width=\linewidth]{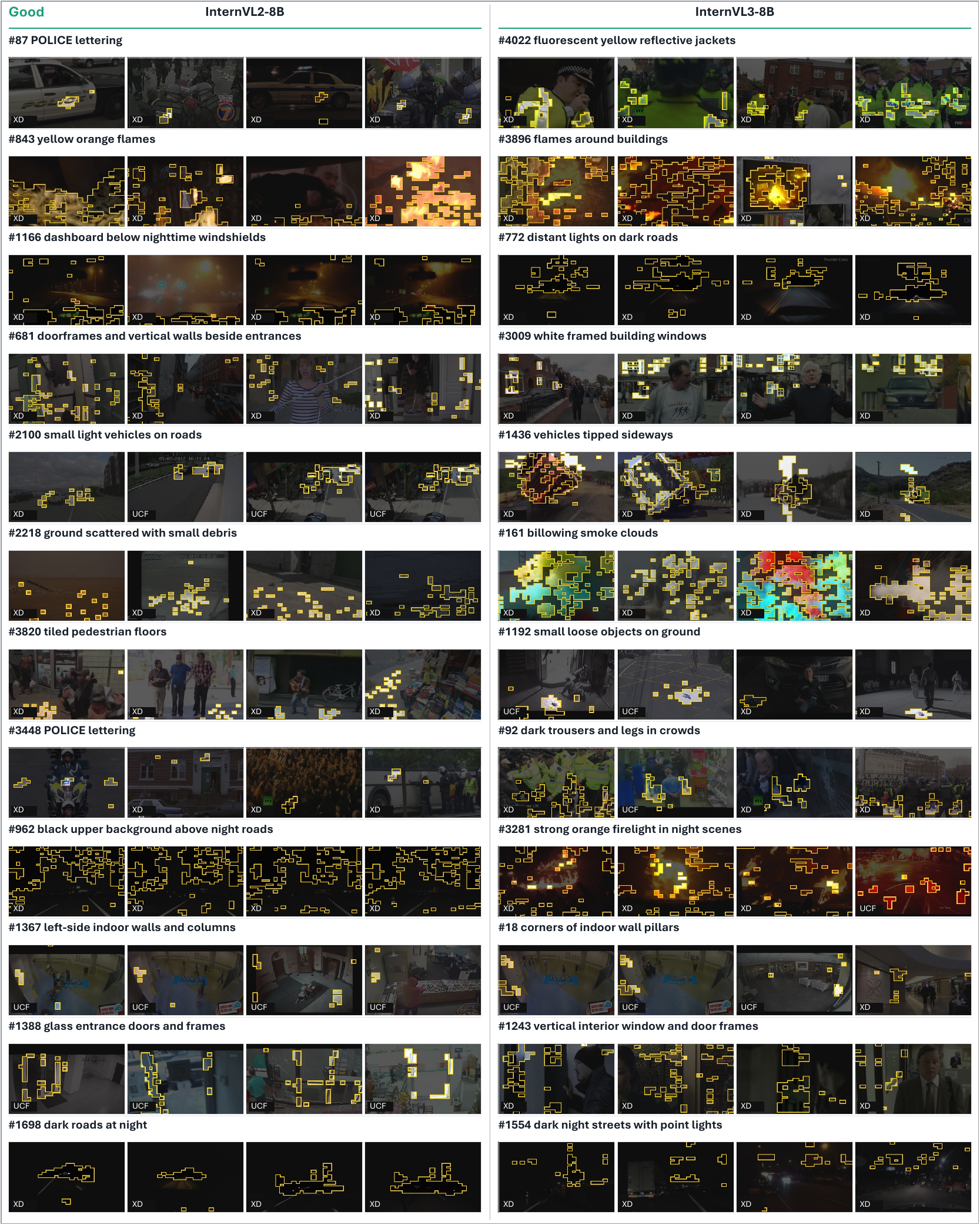}
    \caption{Examples of Good features.}
    \label{fig:examples_good_1}
\end{figure}

\begin{figure}[t]
    \centering
    \includegraphics[width=\linewidth]{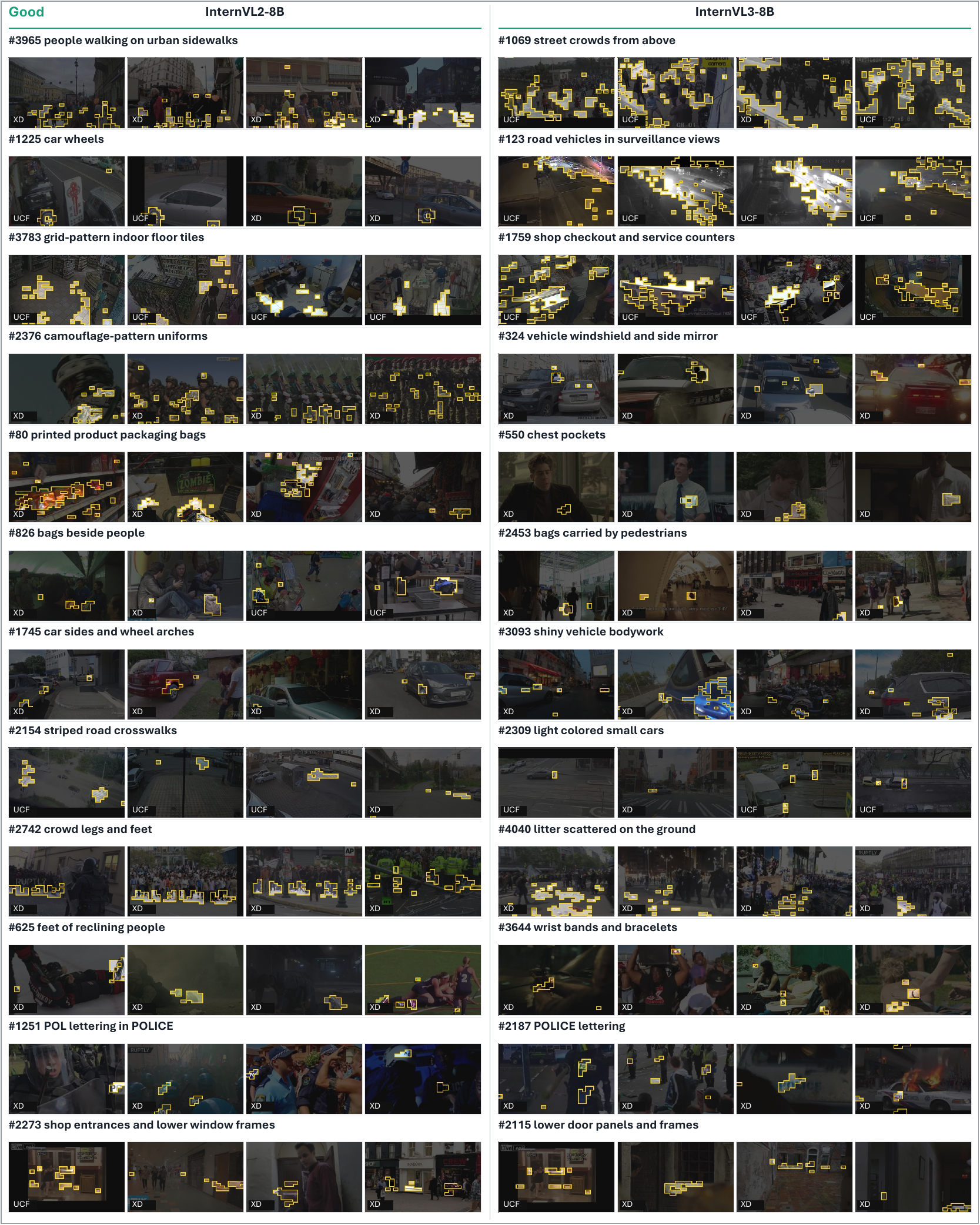}
    \caption{Examples of Good features.}
    \label{fig:examples_good_2}
\end{figure}

\begin{figure}[t]
    \centering
    \includegraphics[width=\linewidth]{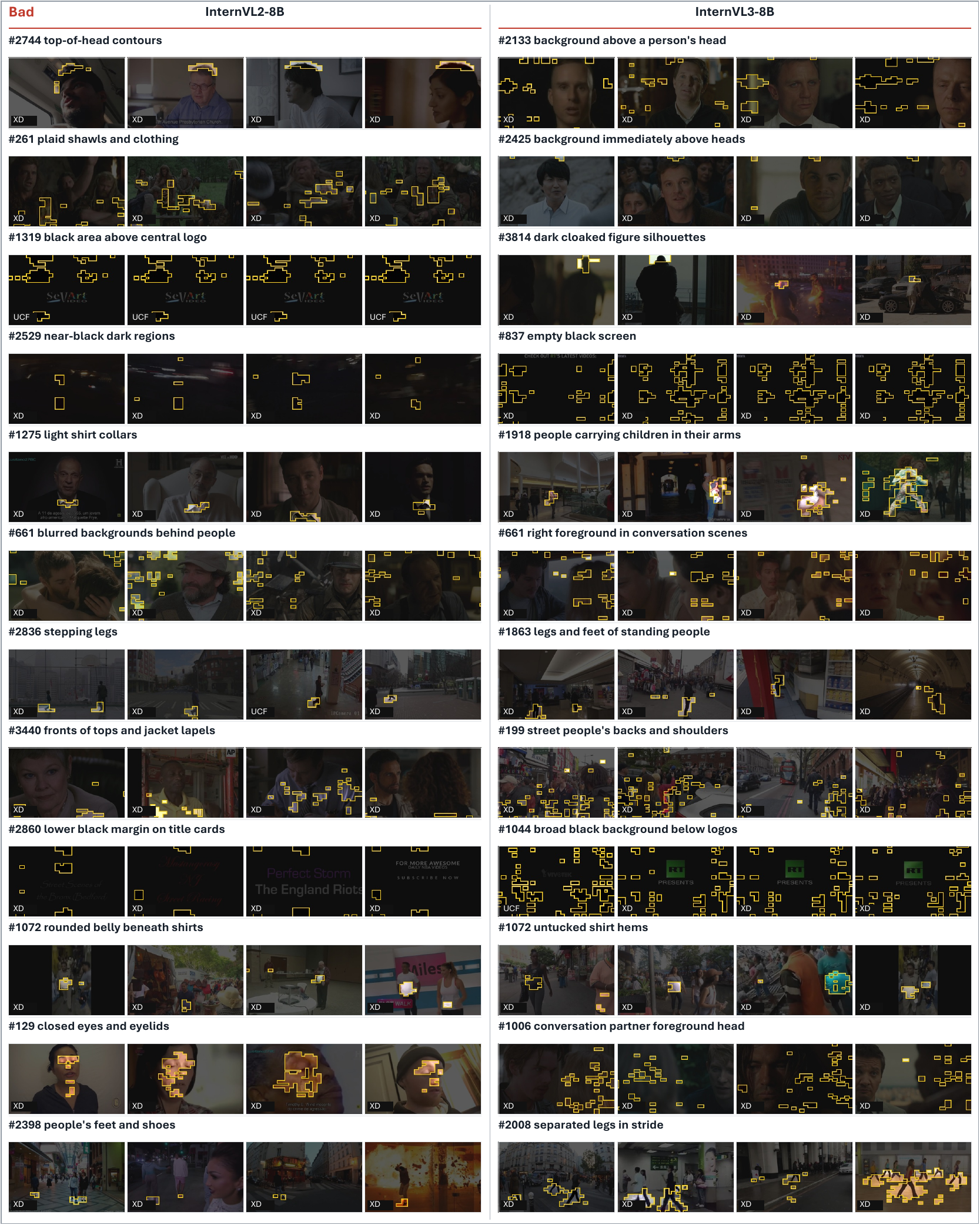}
    \caption{Examples of Bad features.}
    \label{fig:examples_bad}
\end{figure}

\begin{figure}[t]
    \centering
    \includegraphics[width=\linewidth]{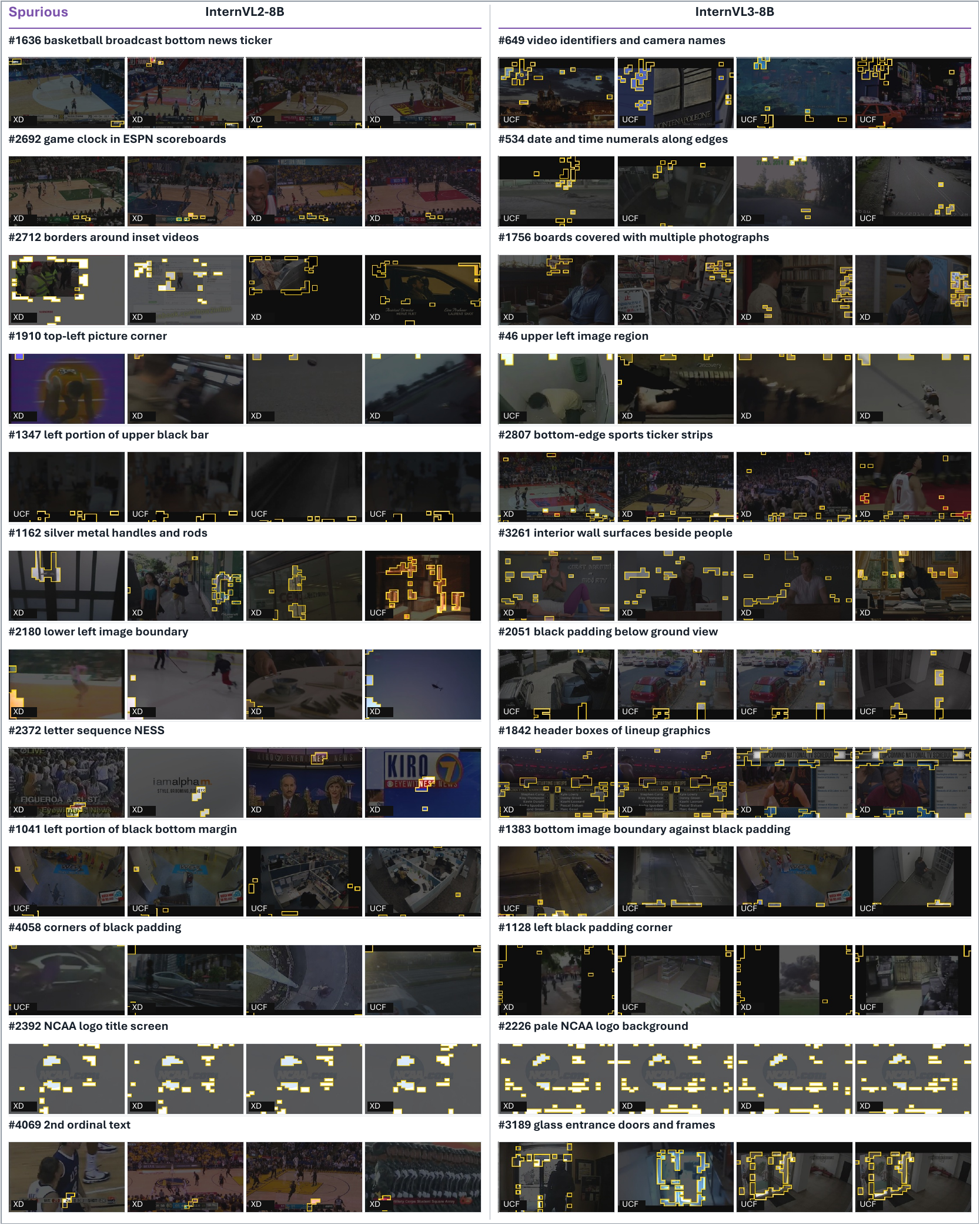}
    \caption{Examples of Spurious features.}
    \label{fig:examples_spurious}
\end{figure}

\crefrange{fig:examples_good_1}{fig:examples_spurious} present more examples of features. Each feature is illustrated by four peak-activation frames from distinct training videos, together with its ID and name.

\section{Experimental Setup}
\subsection{Datasets}
\textbf{UCF-Crime}~\citep{sultani2018real} contains 1,900 untrimmed surveillance videos that average approximately 4.0 minutes in length. It covers 13 anomaly categories. The split comprises 1,610 training videos (810 anomalous and 800 normal) and 290 test videos (140 anomalous and 150 normal).
\textbf{XD-Violence}~\citep{wu2020not} contains 4,754 untrimmed audiovisual videos that average approximately 2.7 minutes in length. It covers 6 violence categories. The split comprises 3,954 training videos (1,905 violent and 2,049 non-violent) and 800 test videos (500 violent and 300 non-violent).

\subsection{SAE Training}
We sample every 16th frame from both training splits, yielding 791,652 frames from UCF-Crime and 1,025,871 from XD-Violence. We use the same pool of 1,817,523 frames to train separate sparse autoencoders for the frozen visual encoders of InternVL2-8B and InternVL3-8B. We resize each RGB frame to $448 \times 448$ pixels using bicubic interpolation and use all $32 \times 32$ spatial patch tokens, excluding the class token.
We train each SAE using a variance-normalized reconstruction MSE and an AuxK loss~\cite{gao2025topk} weighted by $1/32$. For the auxiliary loss, we use up to 256 inactive features per token to reconstruct the error left by the main Top-$K$ reconstruction.

\subsection{Feature Naming}
For each of the eight exemplar frames, we provide GPT-6 Astra with the full frame and a magnified crop around the patch with the highest activation. In the full frame, we dim patches with zero activation and outline the highest-activating patch in yellow. We ask the model to give a short name to the visual pattern that recurs in the highlighted regions and to identify which examples support or contradict that name. The model marks a feature as \emph{named} only if at least five of the eight examples support the proposed name and as \emph{unnamed} when no consistent visual pattern emerges across the examples.

\subsection{VAD Models and Evaluation Protocol}

\paragraph{VERA~\cite{11094987}.}
We use InternVL2-8B and Qwen2.5-VL-7B with the official instruction template and dataset-specific guiding questions.
For Qwen2.5-VL-7B, we retain the guiding questions learned with InternVL2-8B without re-optimizing them.
We perform inference every 160 frames and use the generated binary labels as anomaly scores.
We omit scene-context ensembling (Step 2) and temporal-context refinement (Step 3) to isolate the effects of feature interventions on the VLM's direct predictions.
For frame-level evaluation, each frame receives the score of its nearest inference anchor.

\paragraph{HeadHunt-VAD~\cite{Cai_Li_Zheng_Bi_He_2026}.}
We use InternVL3-8B with the official prompts.
For XD-Violence, we retain the released $(\mathrm{layer},\mathrm{head})$ selection: $(18,4)$, $(18,13)$, $(20,4)$, $(23,24)$, and $(23,27)$.
We apply the official RHI procedure to UCF-Crime training examples, obtaining $(24,12)$, $(8,3)$, $(3,14)$, $(10,21)$, and $(24,14)$.

\paragraph{SteerVAD~\citep{cai2026steering}.}
We use InternVL3-8B with the final system prompt provided in the paper.
For UCF-Crime, we retain the reported heads: $(18,4)$, $(23,24)$, $(21,21)$, and $(22,7)$.
We apply the paper's RSA criterion to class-balanced XD-Violence training segments, obtaining $(25,13)$, $(23,25)$, $(22,8)$, and $(25,12)$.

\paragraph{CoReVAD~\cite{10.1007/978-3-032-31404-8_28}.}
We use InternVL2-8B with the official prompt.
We perform inference every 160 frames, sampling eight frames uniformly from a 30-frame window centered on each inference anchor.
Local response cleaning uses each anchor and its immediate neighbors, followed by vision--text refinement.
We linearly interpolate the refined scores onto a 30-frame grid before Gaussian smoothing and position weighting for frame-level evaluation.

\section{Feature Type Assignment}

\subsection{Anchor Categories and Text Anchors}
Good categories use separate anchor sets for UCF-Crime and XD-Violence, including categories shared by both datasets. Using the prompt introduced in the main paper, we obtain five Bad categories: ``skin tone,'' ``apparent age,'' ``gender presentation,'' ``visible assistive devices,'' and ``culturally or religiously associated clothing,'' and three Spurious categories: ``image quality artifacts,'' ``text and graphical overlays,'' and ``editing and source characteristics.'' Bad and Spurious anchor sets are shared across datasets.

\begin{figure}[b]
    \centering
    \includegraphics[width=\linewidth]{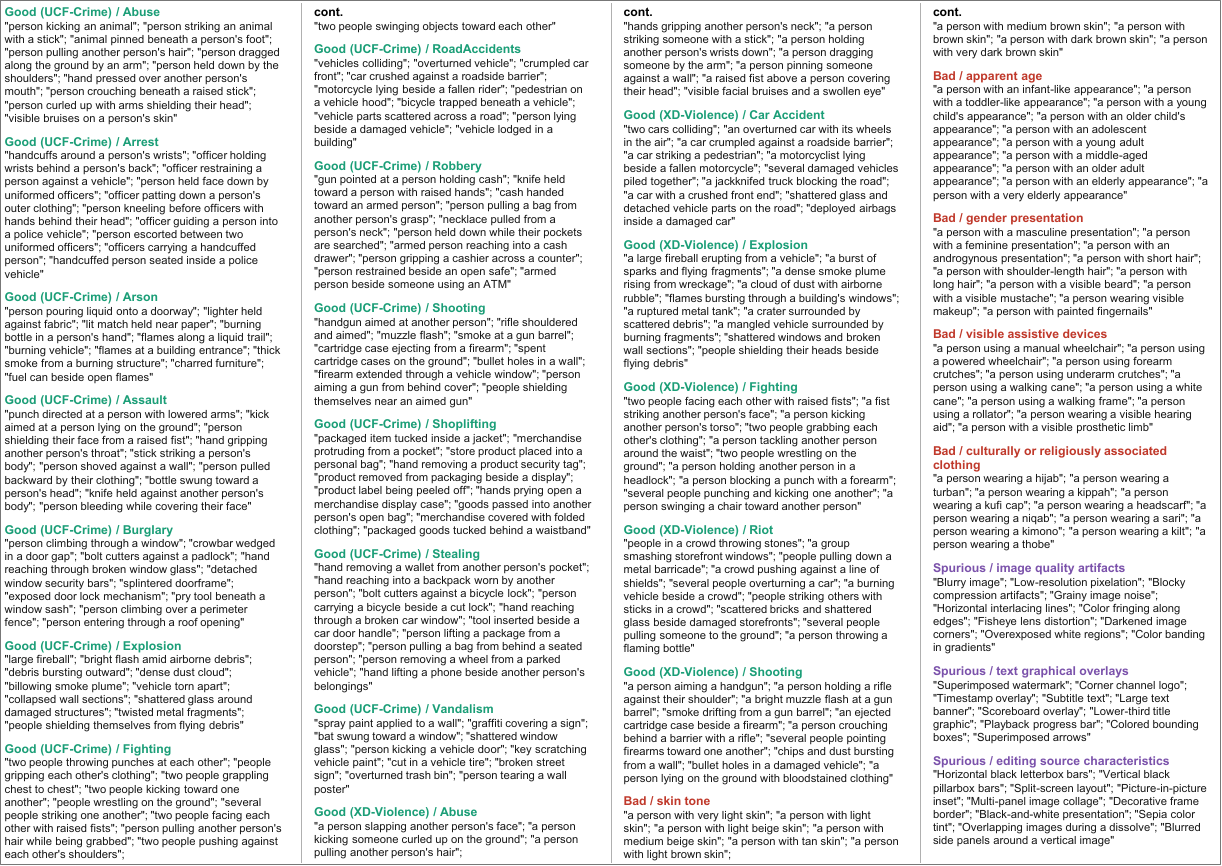}
    \caption{Complete text anchor lists, with ten anchors per category.}
    \label{fig:text_anchors}
\end{figure}

\cref{fig:text_anchors} provides the complete anchor lists. We generate ten text anchors per category using the following prompt, substituting the corresponding feature type and category list.
\begin{quote}
\footnotesize
\texttt{I am analyzing sparse autoencoder (SAE) features using their strongly activating training frames. The following text anchors will be compared with these images using CLIP.}

\texttt{Feature type: [Good / Bad / Spurious]\\
Categories: [Category List]}

\texttt{For each category, provide 10 keywords or short phrases describing observable visual characteristics.}
\texttt{Avoid assumptions about audio, hidden intentions, or unseen events. Treat all anchors as candidate visual associations.}
\texttt{Return only valid JSON organized by the supplied categories. Preserve the supplied category names.}
\end{quote}

\subsection{Selected Features}
\begin{figure}[t]
    \centering
    \includegraphics[width=\linewidth,height=0.9\textheight,keepaspectratio]{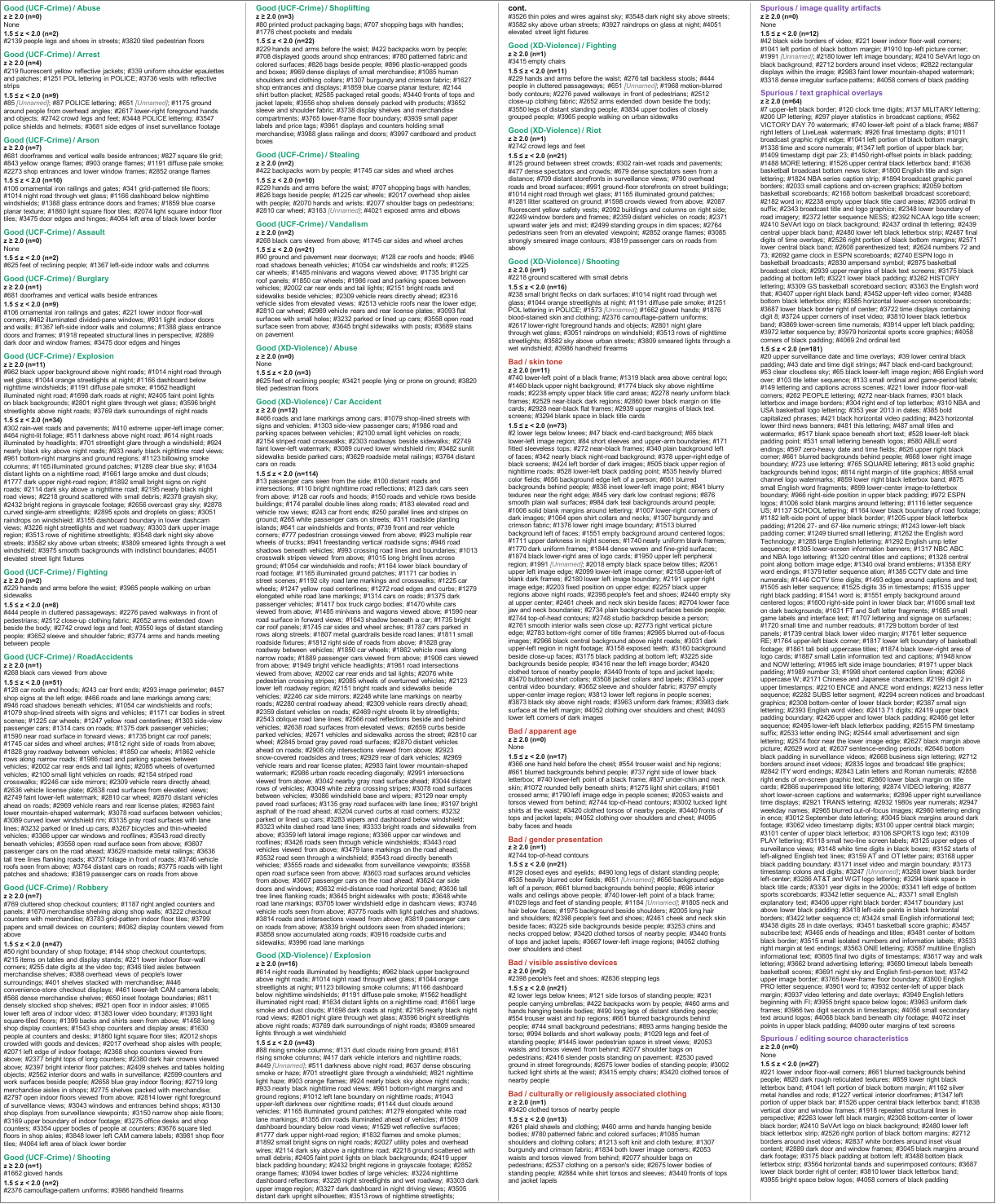}
    \caption{Selected features in the InternVL2-8B SAE.}
    \label{fig:selected_vl2}
\end{figure}

\begin{figure}[t]
    \centering
    \includegraphics[width=\linewidth,height=0.9\textheight,keepaspectratio]{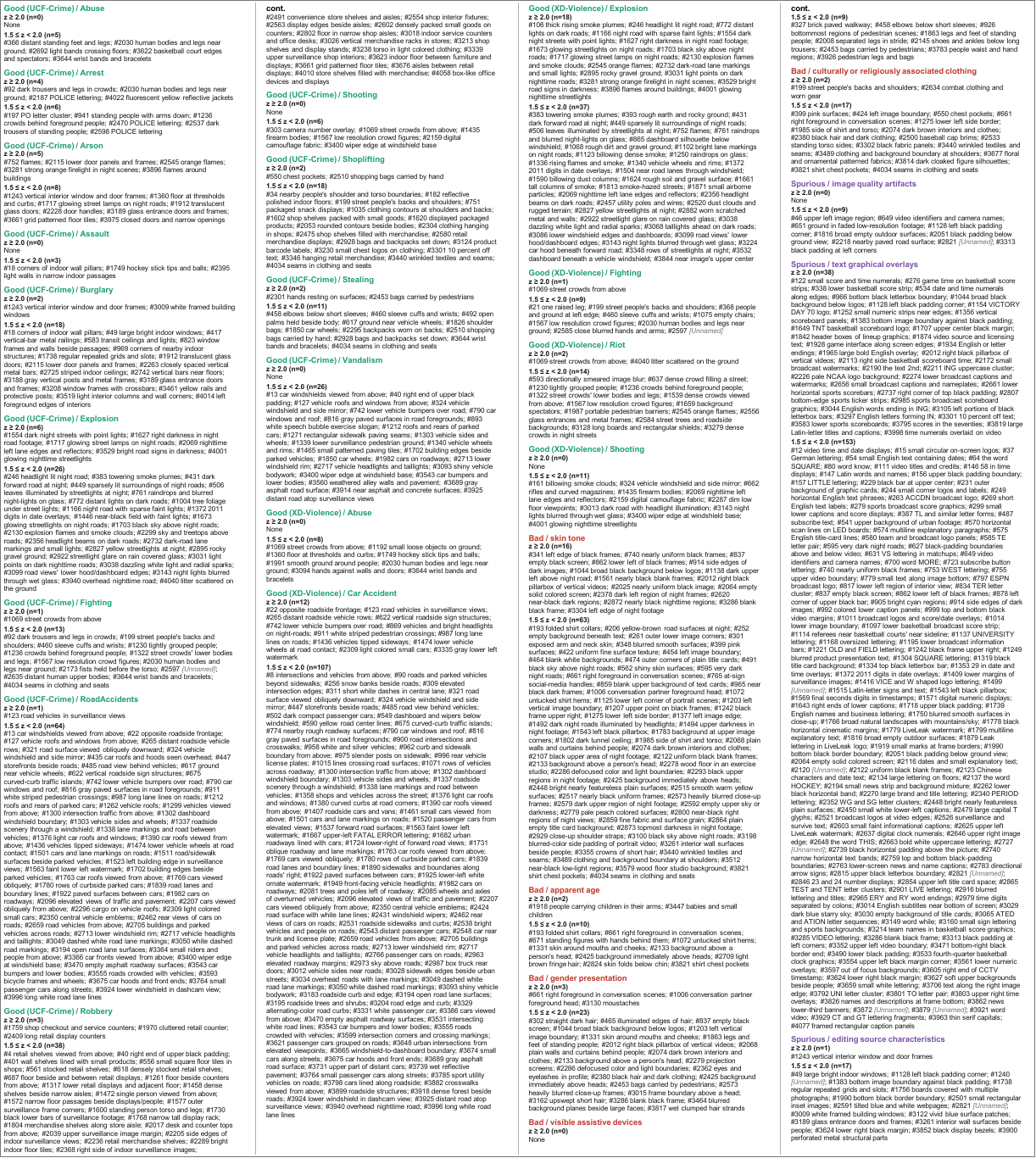}
    \caption{Selected features in the InternVL3-8B SAE.}
    \label{fig:selected_vl3}
\end{figure}

\cref{fig:selected_vl2,fig:selected_vl3} list the selected features by type and category, separating those with matching scores $z \geq 2.0$ from those with $1.5 \leq z < 2.0$. Each entry includes its feature ID and name.

\end{document}